\documentclass[10pt,twocolumn,letterpaper]{article}

\usepackage{color,soul}

\usepackage[pagenumbers]{wacv}              %

\usepackage[accsupp]{axessibility} %

\usepackage[normalem]{ulem}
\makeatletter
\newcommand{\del@crefbox}[1]{\mbox{\del@cref@orig{#1}}}
\newcommand{\del@Crefbox}[1]{\mbox{\del@Cref@orig{#1}}}
\AtBeginDocument{\let\del@cref@orig\cref \let\del@Cref@orig\Cref}
\DeclareRobustCommand{\del}[1]{{\color{red}\begingroup
  \let\cref\del@crefbox \let\Cref\del@Crefbox
  \sout{#1}\endgroup}}
\makeatother

\newcommand{\modelname}{SwineTagNet}
\newcommand{\rosterID}{RosterID}

\graphicspath{{./}{figures/}}
\definecolor{readcorrect}{HTML}{2CA02C}
\definecolor{readmissed}{HTML}{FF7F0E}
\definecolor{readmisread}{HTML}{D62728}
\definecolor{readaccept}{HTML}{2CA02C}
\definecolor{readreject}{HTML}{9E9E9E}

\definecolor{wacvblue}{rgb}{0.21,0.49,0.74}
\usepackage[pagebackref,breaklinks,colorlinks,allcolors=wacvblue]{hyperref}
\hypersetup{
  pdftitle={Synthetic-to-Real Ear Tag Detection and Reading for Swine Re-Identification and Long-Term Tracking},
  pdfauthor={Dong Duong; Anil Bhujel; Daniel Morris},
  pdflang={en-US}
}

\def\wacvPaperID{2483} %
\def\confName{WACV}
\def\confYear{2027}

\title{Synthetic-to-Real Ear Tag Detection and Reading for\\
Swine Re-Identification and Long-Term Tracking}

\author{Dong Duong, Anil Bhujel, Daniel Morris\\
Michigan State University\\
{\tt\small \{duongdon,bhujelan,dmorris\}@msu.edu}
}

\begin{document}
\maketitle
\begin{abstract}
Individual animal re-identification (Re-ID) in group-housed pens is needed for tracking through occlusions but is difficult because of high visual similarity between animals. Ear tags provide unique, fixed identity for each animal and are widely used in swine herds, but are only intermittently visible to a fixed camera. We present \modelname{}, which combines a tag localizer trained on synthetic images with a pretrained reader, requiring no manually labeled ear-tag training images from the target deployment. To identify animals from these sparse reads, we introduce \rosterID{}, an offline method that combines them with anonymous tracks from any tracker. It divides tracks at plausible identity switches and jointly assigns identities to the resulting tracklets using a known roster. When a tracklet's identity remains unresolved, \rosterID{} reports a set of candidate animal IDs. We evaluate \rosterID{} with three off-the-shelf bounding-box trackers and a keypoint tracker on two one-hour clips. With keypoint tracks, HOTA increases from 53.4 to 96.4 on the one-hour development clip and from 49.5 to 85.8 on an independent one-hour held-out clip. When allowed to leave identities unresolved, the system narrows identity to a single candidate for 86.0\% and 59.3\% of annotated animal observations, respectively, with identification precision of 99.6\% and 99.7\%.
\end{abstract}
    
\section{Introduction}
\label{sec:intro}

\begin{figure}
  \centering
  \includegraphics[width=0.91\linewidth]{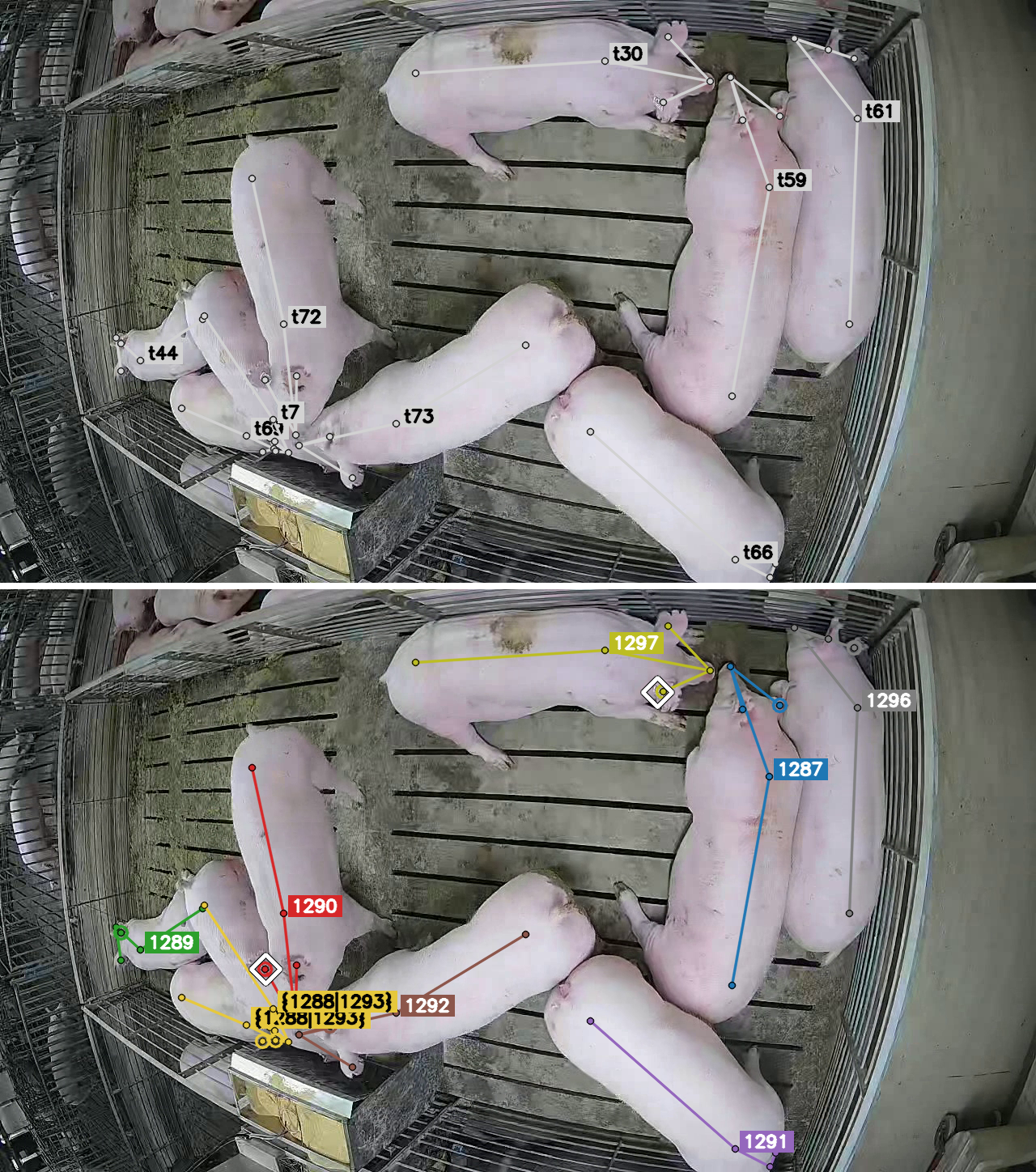}
   \caption{Ear tag-based ID. Top: a frame with anonymous keypoint tracking. Bottom: ear tags are detected (diamonds) and read as four-digit IDs, and all tracklets in the clip are considered jointly against the pen roster. Unresolved identities are reported as candidate sets, as for the two pigs marked \(\{1288,1293\}\).}
   \label{fig:tracked_frame}
\end{figure}

Individual animal tracking and identification within group-housed herds is a cornerstone of Precision Livestock Farming (PLF)~\cite{BHUJEL2025109718}: continuous tracking detects subtle behavioral shifts that provide early indicators relevant to health and welfare management, and manual observation is infeasible at commercial scale~\cite{RAJAGUKGUK2025101539}. Commercial barns, however, introduce extreme occlusion and visual homogeneity between animals, breaking long-term tracking.

Our goal is continuous localization and identification of individual swine in group-housed pens, as in Fig.~\ref{fig:tracked_frame}, to enable downstream activity analytics. Standard spatial and motion-based trackers effectively associate frames over the short term, but fragment and switch identities during dense huddling or prolonged occlusion. Radio-frequency identification (RFID) at feeders~\cite{COMPTE2025128466} can re-identify animals but adds hardware complexity and remains ambiguous when multiple animals occupy the sensor zone simultaneously. Appearance-based re-identification (Re-ID) avoids that hardware complexity, but commercial swine are visually homogeneous and featureless~\cite{wutke_multistage_2025}, and their appearance changes with mud, skin abrasions, and age. Alphanumeric ear tags, already standard in commercial herds, offer a vision-based anchor. However, existing systems require extensive human annotation~\cite{psotasensors2020}, custom tag designs~\cite{pictag}, or distinct coat patterns~\cite{opencowid} that do not translate to swine. In contrast, our tag localizer uses existing text-based tags without manually labeled ear-tag images from the target deployment.

We propose \modelname{} and \rosterID{} for identifying animals from sparse ear-tag reads. \modelname{} combines an ear-tag localizer trained on synthetic images with a pretrained reader. \rosterID{} combines these reads with anonymous tracks and a known pen roster to assign identities jointly, retaining candidate sets for unresolved tracklets.\footnote{Code: \url{https://github.com/Cu64/SwineTagNet}}

Our contributions are:
\begin{itemize}
    \item \textbf{Sim-to-real tag recognition.} We train an ear-tag localizer on synthetic images and use a pretrained reader to read tag IDs, requiring no manually labeled ear-tag images from the target deployment.
    \item \textbf{Joint identity assignment.} \rosterID{} combines sparse identity evidence with tracking information in a joint optimization over tracklets that is agnostic to the tracker and identity source.
    \item \textbf{Explicit identity ambiguity.} \rosterID{} retains sets of candidate animal IDs for unresolved tracklets. We illustrate their downstream use through feeder dwell-time estimation.
\end{itemize}

\begin{figure}[t]
    \centering
    \includegraphics{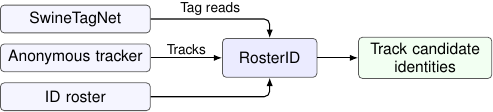}
    \caption{\textbf{System overview.} \rosterID{} assigns identities jointly, retaining candidate sets for unresolved tracklets.}
    \label{fig:architecture}
    \vspace{-10pt} %
\end{figure}

\section{Related work} \label{sec:literature}

Multi-object tracking (MOT) for livestock predominantly follows the tracking-by-detection paradigm. Early approaches relied heavily on SORT-family association frameworks based on motion and spatial cues.
These spatial-only methods struggle during periods of dense animal huddling or prolonged occlusions. To mitigate these assignment failures, contemporary tracking architectures integrate deep appearance feature embeddings to enforce identity continuity~\cite{HUANG2025111070, TU2026107089, COMPTE2025128466, Bhujel2021}. Methods such as JDE~\cite{JDETracker}, FairMOT~\cite{FairMOTtracking}, DeepSORT~\cite{DeepSORT} and BoT-SORT~\cite{BoTSORT} use weighted spatial-appearance association for Re-ID.
Nevertheless, these methods are vulnerable to ambiguities from visually homogeneous animals with near-identical profiles.

To isolate identity verification from the detection backbone, alternative methodologies employ decoupled, standalone deep Re-ID networks. For instance, Odo \etal.~\cite{ODO202589} utilized a standalone Vision Transformer (ViT) fine-tuned on individual swine Re-ID pairs, solving a minimum-cost linear-assignment problem to stitch disjoint tracklets, while Compte \etal.~\cite{COMPTE2025128466} built an ID classifier based on convolutional features. Appearance-based Re-ID remains sensitive to large posture changes and changes in appearance caused by mud accumulation. These methods have significant ID confusion even with swine that have distinctive body marks. Our system instead uses ear-tag text as identity evidence.

Beyond livestock, idtracker.ai~\cite{romero2019idtracker} learns visual appearance features to identify unmarked animals. Other methods use explicit identity markers: BEEtag~\cite{crall2015beetag} identifies insects from attached visual codes, and Camilleri \etal~\cite{camilleri2023nonvisual} assign identities to mouse tracklets using RFID-derived location evidence and integer linear programming.

Ear tags have also been used to identify individual pigs. Psota \etal.~\cite{psotasensors2020} classify ear-tag image crops into known identities, while Wutke \etal.~\cite{wutke_multistage_2025} use a multistage pipeline to localize tags and read their printed numbers. Both approaches train their tag models on manually annotated images.

Synthetic training has been used for scene-text detection~\cite{gupta2016synthetic}. PICtag~\cite{pictag} also uses synthetic training for livestock identification, with custom tags designed for computer reading. We train \modelname{}'s localizer on synthetic images of existing commercial ear-tag designs with alphanumeric identifiers.
\section{Materials and methods}
\label{sec:method}

Our system combines \modelname{} for tag localization and reading (\cref{sec:swinetagnet}), an anonymous tracker (\cref{sec:tracker}), and \rosterID{} for identity assignment (\cref{sec:identity}; \cref{fig:architecture}).  All animal procedures were reviewed and approved by the Michigan State University Institutional Animal Care and Use Committee (IACUC: PROTO202500254).

\subsection{Animal and pen environment}

Our \(4.8\text{~m} \times 2.4\text{~m}\) pens have overhead RGB surveillance cameras (EmpireTech IPC-T45IR-AS-S3) recording at \(15\text{~FPS}\) and \(1280 \times 720\) resolution. Each pen houses nine 26-week-old female purebred Yorkshire pigs wearing standard commercial ear tags on the right pinna with four-digit numeric identifiers. Identifiers are issued in sequence within a pen. The camera is mounted \(2.44\text{~m}\) above the floor in a corner, tilted roughly \(5^\circ\) to cover the whole pen; tags are legible when facing the camera within a \(2\text{~m}\) radius beneath it (Fig.~\ref{fig:tracked_frame}).

\subsection{\modelname{}}
\label{sec:swinetagnet}
Our synthetic-data pipeline is designed to support transfer to different commercial tag designs: adapting the procedural tag model provides training data for the tag localizer without collecting or manually annotating images from the target deployment.

\subsubsection{Synthetic data creation}
\label{sec:synthetic_data}

We generate fully synthetic training sets by procedurally texturing virtual ear tags and compositing them onto randomized backgrounds, extending PICtag~\cite{pictag} with explicit quadrilateral detection alongside alphanumeric reading for standard commercial geometries.

\begin{figure}[t]
  \centering
  \includegraphics[width=\linewidth]{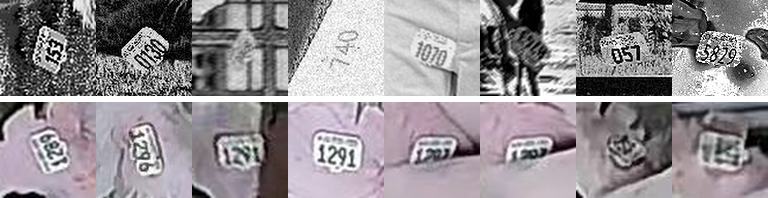}
   \caption{Synthetic training tags (top) vs. real ear tags (bottom)}
   \label{fig:synthreal}
   \vspace{-10pt}
\end{figure}

Each training instance is a \(224 \times 224\) grayscale image with one to three synthetic ear tags composited over a random MS-COCO crop~\cite{lin2014microsoftCOCO}. For each tag, we render a random alphanumeric string with randomized typography and stroke weight onto a template, then apply mud, debris, and shadow overlays from further COCO crops. These generated tags are projected onto the background under random shear, scale, and rotation, and the composite image is augmented with unsharp masking, motion blur, JPEG artifacts, additive Gaussian noise, and contrast adjustment. \cref{fig:synthreal} contrasts synthetic training inputs with real-world samples.

\subsubsection{Model design}
\begin{figure*}[t]
  \centering
  \resizebox{1\textwidth}{!}{\includegraphics{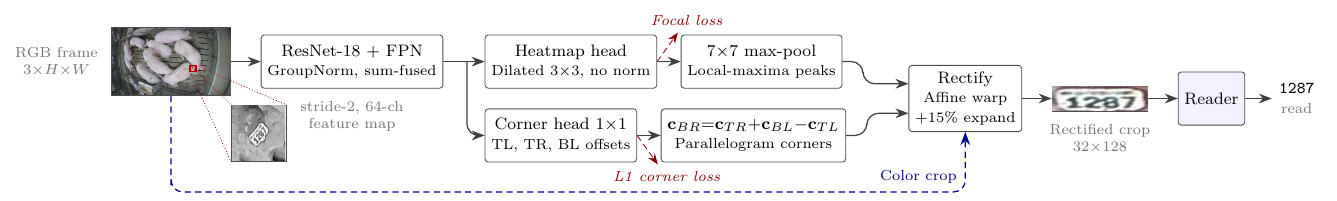}}
    \caption{
    \textbf{Architecture of \modelname{}}. An RGB frame is converted to grayscale for localization with a ResNet-18 + FPN backbone and two anchor-free heads: a center heatmap and three quadrilateral corner offsets. The fourth corner is estimated using a parallelogram approximation. The predicted region is expanded by 15\%, and the corresponding RGB region is rectified into a \(32\times128\) crop for reading.}
   \label{fig:archi}
   \vspace{-10pt}
\end{figure*}

\modelname{} combines a ResNet-18--FPN backbone, an anchor-free tag-localization head, and a text reader (\cref{fig:archi}).

\paragraph{Backbone:} A ResNet-18~\cite{resnet} encoder, adapted to single-channel grayscale input, feeds a Feature Pyramid Network (FPN) where multi-scale feature levels are bilinearly upsampled into a stride-2, 64-channel map; the high resolution is necessary as peripheral ear tags can be as small as \(10 \times 20\) pixels in the full frame. Batch Normalization~\cite{batchnorm} is replaced with Group Normalization~\cite{groupnorm}, as batch statistics are known to hinder sim-to-real transfer~\cite{bigtransfer}.

\paragraph{Detection head:} We implement an anchor-free localization head based on CenterNet~\cite{centernet}. The center heatmap is predicted with a dilated \(3 \times 3\) convolution (dilation 4) for an expansive receptive field, and we extend center regression to oriented parallelograms by regressing three corner offsets relative to the predicted center. The fourth corner is estimated using a parallelogram approximation, \(\mathbf{c}_{\mathrm{BR}} = \mathbf{c}_{\mathrm{TR}} + \mathbf{c}_{\mathrm{BL}} - \mathbf{c}_{\mathrm{TL}}\). Peak suppression uses a \(7 \times 7\) max-pooling kernel to filter adjacent false positives.

\paragraph{Reading head:} Each predicted tag quadrilateral is expanded symmetrically by 15\%. The corresponding region in the original RGB frame is then rectified into a \(32 \times 128\) crop using Kornia~\cite{kornia}. We use frozen pretrained PARSeq~\cite{parseq} to read the tag IDs from these crops. For comparison, we also evaluate a custom Transformer reader trained entirely on our synthetic data.

\subsubsection{Model training}
\label{sec:swinetagnet_training}
We train on 50,000 synthetic images for 10 epochs at batch size 64 with AdamW~\cite{Adamwloshchilov2017} and a learning rate of \(4\times10^{-4}\). The total loss is
\begin{equation}
    \mathcal{L} = \mathcal{L}_{\mathrm{heatmap}} + \mathcal{L}_{\mathrm{corners}} + \lambda \mathcal{L}_{\mathrm{chars}}
\end{equation}
where \(\mathcal{L}_{\mathrm{heatmap}}\) is the focal heatmap loss of~\cite{centernet}, \(\mathcal{L}_{\mathrm{corners}}\) the L1 loss on the three regressed corners, and \(\mathcal{L}_{\mathrm{chars}}\) a per-character cross-entropy loss applied only when the baseline reader is jointly trained (\(\lambda=3\); \(\lambda=0\) with the PARSeq head). The target heatmap contains a Gaussian centered at each ground-truth tag location, as in~\cite{centernet}. Training uses no real images except for one negative-mining configuration in~\Cref{tab:main}; the deployed tag localizer uses synthetic training images only.

\subsubsection{Model evaluation}
\label{sec:swinetagnet_eval}

We evaluate \modelname{} on the manually curated real test set of \cref{sec:results}, reporting detection Average Precision (\(\text{AP}\)) at a quadrilateral intersection over union (\(\text{IoU}\)) of \(0.5\), mean corner error in pixels, and end-to-end recognition accuracy, where any localization miss or character error is a failure. All metrics are mean \(\pm\) half-range over three training seeds.

\subsection{Keypoint detector and tracker}
\label{sec:tracker}

While \rosterID{} works with any tracker, we use a keypoint detector and tracker because the detected keypoints also provide head locations, which indicate whether a pig is at the feeder. We adopt DEKR~\cite{DEKR}, a bottom-up pose estimator on an HRNet-W32~\cite{HRNet} backbone, to detect five anatomical keypoints per pig: snout, left ear, right ear, shoulder and rump.
The CrowdPose-pretrained model was fine-tuned on a 5-keypoint set of 3,788 images: 415 frames from our pen and 3,373 public livestock images~\cite{psotasensors2020}. The 415 frames come from sessions disjoint from all evaluation clips.

Detected keypoints are linked across frames by a constant-velocity Kalman filter~\cite{kalman1960} on the track centroid, with per-frame association minimizing
\begin{equation}
  c = (1-w)\,d_{\text{M}} + w\,d_{\text{KP}}
  \label{eq:cost}
\end{equation}
where \(d_{\text{M}}\) is the Mahalanobis distance between the predicted centroid and each detection and \(d_{\text{KP}}\) is the mean Euclidean distance over mutually visible keypoints. The resulting assignments are resolved globally by the Hungarian algorithm~\cite{Hungarian}. Unmatched tracks are buffered and re-enter the active set if a compatible detection appears within \(T_{\max}=30\) frames (\(2\)\,s).

\subsection{\rosterID{}}
\label{sec:identity}
\rosterID{} assigns identities to tracklets using sparse, noisy tag reads and reports candidate sets for unresolved identities. It is agnostic to the tracker and identity source.

The inputs are anonymous tracks (\cref{sec:tracker}), reads from \modelname{}, and a pen roster \(\mathcal{R}\) with \(N\) IDs. Each ID \(n\) has \(L\) characters \(n_\ell\) from alphabet \(\Sigma\). Each read \(r\) provides a tag center \(c\), a recognized tag ID, and an \(L \times |\Sigma|\) array \(\pi_r\) of character confidences. Row \(\pi_r[\ell]\) is a distribution over \(\Sigma\) at position \(\ell\).

Tag reads are attributed to tracks present in the same frame, \(\mathcal{P}(r)\), using weights \(w_{r\to t}\). For box tracks, hard containment is used so a tag outside every box or inside two overlapping boxes is dropped:
\begin{equation}
    w_{r\to t} = \begin{cases}
    1, & \text{\(c\) is in the unique box in \(\mathcal{P}(r)\)} \\
    0, & \text{otherwise}.
    \end{cases}
    \label{eq:assoc-contain}
\end{equation}
For keypoint tracks, we use Gaussian weights:
\begin{equation}
  w_{r\to t}=\frac{\exp\big(-\tfrac12(\lVert c-a_t\rVert / \sigma s_t)^2\big)}
                  {\sum_{t'\in\mathcal{P}(r)}\exp\big(-\tfrac12(\lVert c-a_{t'}\rVert / \sigma s_{t'})^2\big)}
  \label{eq:assoc-soft}
\end{equation}
where the anchor \(a_t\) is the tagged-ear position, the scale \(s_t\) is the inter-ear span, and \(\sigma{=}0.45\). Terms below \(10^{-3}\) are dropped before normalizing, so a read with no track nearby is discarded rather than assigned to the nearest one.

Anonymous trackers can switch identities when two animals cross or become occluded. After a switch, later tag reads associated with that track may belong to a different animal. We therefore divide tracks where a switch is plausible and jointly assign identities to the resulting tracklets.

\paragraph{Tracklets:} We use two signals to locate possible identity switches. The first detects centroid motion that is unusually large relative to the track's typical speed. For consecutive detections at frames \(f\) and \(f'\),
\begin{equation}
  \lVert c_{f'}-c_{f}\rVert - (f'-f)\,\bar{v} \;>\; \rho, \quad \rho = \max(\alpha b,\; 4 v_{95})
  \label{eq:motioncut}
\end{equation}
Here, \(\bar{v}\) and \(v_{95}\) are the median and 95th-percentile consecutive-frame displacements, and \(b\) is the median body size. Body size is the maximum pairwise keypoint span for keypoint tracks and \(\sqrt{wh}\) for box tracks. We use \(\alpha=0.15\) for keypoints and \(0.17\) for boxes, corresponding to an approximately \(40\)-pixel tolerance at 720p in both cases.

To limit fragmentation, consecutive cuts must be more than 20 frames apart. To suppress jitter, we compare the median centroids in the 15 frames (\(1\)\,s) before and after a proposed cut. We discard the cut if these medians are within \(\rho\) of each other and no other track is within \(\rho\) of the earlier median. Because the motion rule is deliberately sensitive, we rejoin consecutive tracklets from the same original track when both sides contain at least two roster-valid reads of the same tag. This rejoining rule applies only to motion-based cuts.

A crossing may produce no centroid jump, so the second signal uses the tracker's assignment cost. At each frame, the Hungarian step accepts a set of matches. For every pair of accepted matches \((t\!\to\!d,\,t'\!\to\!d')\) whose exchange was also admissible, we record the \emph{swap margin}
\begin{equation}
  \delta = \big[c(t,d') + c(t',d)\big] - \big[c(t,d) + c(t',d')\big] \;\ge\; 0
  \label{eq:margin}
\end{equation}
where \(c\) is the cost in \cref{eq:cost}. A margin near zero means that the tracker had little preference between the accepted assignments and their exchange. Consecutive low-margin frames for the same pair (\(\delta < \theta\), \(\theta=10\)) are grouped into an uncertain-association interval when they are separated by at most 150 frames (\(10\)\,s). We divide both tracks at the frame with the smallest margin. Unlike motion-based cuts, uncertain-association cuts are retained as hard boundaries and are never rejoined.

\paragraph{Evidence:} Treating character positions as conditionally independent, we convert each read into a roster-normalized identity score,
\begin{equation}
  P(n\mid r) = \frac{\prod_{\ell=1}^{L}\pi_r[\ell]\,(n_\ell)}{\sum_{m\in\mathcal{R}}\prod_{\ell=1}^{L}\pi_r[\ell]\,(m_\ell)},
  \label{eq:softvote}
\end{equation}
following~\cite{psotasensors2020} in using roster-normalized scores as soft identity evidence. We pool this evidence by tracklet rather than by frame. Tracklet \(i\) has vote \(v_i(n)=\sum_{r} w_{r\to i}P(n\mid r)\), and the objective uses \(R_i(n)=\max(v_i(n)-\nu,\,0)\) with read-noise floor \(\nu=0.5\). Identifiers within a pen often occupy a contiguous numeric range, so a single-character error can produce another valid roster entry. The floor removes one uncorroborated read while retaining repeated, consistent evidence.

\paragraph{Joint assignment:} We jointly assign identities to all tracklets, using tag evidence and tracker continuity while enforcing that one identity cannot appear at two separate locations in the same frame. Let \(\mathcal{S}\) be the tracklets. A \emph{continuity edge} \(e=(i,j)\) links two tracklets that may represent the same animal across a boundary; \(\mathcal{E}\) is the set of these edges, and \(w_e>0\) measures the evidence for that continuation. Let \(\mathcal{P}\) contain the tracklet pairs observed as spatially separate in the same frame. We test separation using Object Keypoint Similarity (OKS)~\cite{lin2014microsoftCOCO} for keypoint tracks or box IoU for box tracks, considering only detections above a minimum size. Let \(x_{i,n}\in\{0,1\}\) indicate that tracklet \(i\) is assigned identity \(n\), and let \(y_{e,n}\in[0,1]\) indicate that the two tracklets joined by \(e\) are both assigned identity \(n\). We solve
\begin{equation}
  \max_{x,y}\;\; \sum_{i,n} R_i(n)\,x_{i,n} \;+\; \sum_{e,n} w_e\, y_{e,n} \;-\; \varepsilon \sum_{i,n} x_{i,n}
  \label{eq:milp}
\end{equation}
as a mixed-integer program, subject to
\begin{equation}
  \sum_{n} x_{i,n} \le 1, \quad
  x_{i,n} + x_{j,n} \le 1, \quad
  \begin{aligned}
    y_{e,n} &\le x_{i,n}\\[-1pt]
    y_{e,n} &\le x_{j,n}
  \end{aligned}
  \label{eq:milpcons}
\end{equation}
for every \(i\in\mathcal{S}\), \((i,j)\in\mathcal{P}\), \(e=(i,j)\in\mathcal{E}\), and \(n\in\mathcal{R}\). The first constraint assigns at most one identity to a tracklet, allowing the optimizer to leave it unresolved. The second prevents two spatially separate tracklets in the same frame from receiving the same identity. The last two inequalities force \(y_{e,n}=0\) unless both linked tracklets receive identity \(n\); because \(w_e>0\), the optimizer sets \(y_{e,n}=1\) when they do, adding the continuity reward \(w_e\). The penalty \(\varepsilon=10^{-3}\) leaves a tracklet unassigned when it has no supporting evidence.

The edge weight depends on the type of boundary between the tracklets. Uncertain-association cuts use \(w_e = \kappa\min(\delta_{\min}, \delta_{\mathrm{cap}})\) with \(\kappa{=}0.1\) and \(\delta_{\mathrm{cap}}{=}50\). A large assignment margin provides stronger evidence for retaining the same identity across the cut. A near-zero margin provides little continuity evidence, allowing the reads on either side to determine the identities independently. Motion-residual cuts and cross-track handoffs use the geometric analogue \(w_e = \kappa\min(\max(d_{\mathrm{alt}} - d_{\mathrm{cont}},\,0),\, \delta_{\mathrm{cap}})\), where \(d_{\mathrm{cont}}\) is the centroid displacement across the junction and \(d_{\mathrm{alt}}\) is the distance to the nearest other track detection within \(\pm75\) frames. A junction with an equally plausible alternative receives no continuity edge.

\paragraph{Stability commits and candidate sets:} Let \(V^{\star}\) be the optimum of \cref{eq:milp}, and let \(V^{\star}_{\neg(i,n)}\) be the optimum obtained when \(x_{i,n}\) is fixed to zero. We make a stability commit for tracklet \(i\) with its optimization-assigned identity \(n^{\star}\) only when excluding that identity lowers the objective by at least \(\gamma\):
\begin{equation}
  \text{stability commit } i \to n^{\star} \iff V^{\star} - V^{\star}_{\neg(i,n^{\star})} \;\ge\; \gamma .
  \label{eq:commit}
\end{equation}
If the objective decreases by less than \(\gamma\), the constrained solution provides a plausible alternative. We add that identity to the candidate set, forbid all candidates found so far, and re-solve until no further near-optimal identity is assigned or the set contains four identities. The tracklet then abstains with this set; four is a computational cap. All solves use a zero relative optimality gap so that solver tolerance cannot affect the test.

We further narrow unresolved identities using the constraint that one animal cannot occupy two separate locations in the same frame. When a tracklet reports identity \(n\), we remove \(n\) from the candidate sets of all co-present, spatially separated tracklets. If roster exclusion leaves a tracklet with one candidate, we assign that identity and repeat the exclusion. Tracklets that received no initial assignment begin with the full roster. After applying both the stability test and roster exclusion, we report a sole uncontested candidate as the identity; otherwise, the remaining candidates form the set \(\mathcal{A}(i)\). If two separated tracklets are both reduced to the same identity, neither is named. This roster-exclusion step updates the reported identities and candidate sets without rerunning the joint optimization.

\paragraph{Operating points:} At the \emph{abstain} point, \rosterID{} reports a single identity only after a stability commit or after roster exclusion leaves one candidate; all other detected instances retain their candidate sets. At the \emph{force} point, a second global solve assigns an identity wherever possible by adding a uniform bonus \(\beta=0.05\) to every \(x_{i,n}\). Because \(\varepsilon<\beta\) and the bonus is much smaller than the evidence from a corroborated read, it favors assignment over abstention without overriding tag evidence. The final force output retains identities reported at the abstain point and fills the remaining tracklets from this second solve. Exclusivity holds within each solve but not between their combined assignments, allowing the duplicates reported in \cref{sec:limitations}.

\paragraph{Scaling:} Stability testing requires repeated optimization and dominates runtime. We therefore partition each clip at boundaries crossed by neither continuity edges nor uncertain-association intervals. The initial and force-point solves remain global, but each stability test re-optimizes one window while fixing boundary-crossing tracklets to their initial global assignments. This restriction can exclude alternatives and overestimate the objective decrease, so the windowed test may make stability commits that the full-clip test would leave ambiguous. The supplementary material quantifies the computational tradeoff.

\paragraph{Evaluation metrics:} We evaluate tracking with HOTA~\cite{hota} and conventional IDF1~\cite{idf1}, neither of which requires predicted identities to match the ground-truth tag IDs. To evaluate identification, we also report tag-locked IDF1 (IDF1\(_{\mathrm{tag}}\)), which requires the predicted and ground-truth tag strings to match, and IDAcc, the percentage of tagged ground-truth instances assigned the correct tag ID, counting missed detections as errors.

We evaluate the two operating points differently because association metrics treat every abstaining tracklet as a new anonymous identity and therefore count abstention as fragmentation. At the force point, where detected tracklets receive identities, we report HOTA, IDF1\(_{\mathrm{tag}}\), and IDAcc. At the abstain point, we report percentages for Named, each candidate set size, and Undet., calculated over all annotated animal instances with known tag IDs. Named includes reported identities and singleton candidate sets. Precision is the percentage of correct tag IDs among predictions with a reported identity that are spatially matched to ground truth.

\subsection{Application: feeder time with ambiguity}
\label{sec:application}
We use feeder dwell time to illustrate an identity-dependent measurement. We define a fixed region \(\mathcal{F}\) over the trough and count a tracklet as feeding when its snout keypoint or ear midpoint lies inside. Let \(\tau_i\) be the number of such frames for tracklet \(i\) multiplied by the frame interval \(\Delta t\). Because some identities remain unresolved, we compute lower and upper bounds on dwell time for each identity:
\begin{equation}
  T_n^{-}=\!\!\sum_{i:\mathcal{A}(i)=\{n\}}\!\!\tau_i
  \quad \mathrm{and} \quad
  T_n^{+}=T_n^{-}+\!\!\sum_{i:\,n \in \mathcal{A}(i),\,|\mathcal{A}(i)|>1}\!\!\tau_i
  \label{eq:feedertime}
\end{equation}
Here, \(\mathcal{A}(i)=\{n\}\) when \rosterID{} reports identity \(n\) and contains the remaining candidates when it abstains. The lower bound counts dwell assigned to \(n\), whereas the upper bound also includes every unresolved tracklet that could be \(n\).

This is a valid but loose bound because it treats each tracklet's ambiguity independently. If two tracklets both report \(\{n,m\}\), the upper bound for each identity includes the dwell time of both tracklets.

\section{Results and discussion}
\label{sec:results}
Our full pen videos and annotations are freely available~\cite{duongDataset2026}.
We evaluate tag localization and reading on a manually annotated test set of 888 ear tags from 399 images, 387 of them deemed legible by human experts, spanning tag areas from \(30\) to \(1200\)\,px\(^2\); the keypoint pose model is evaluated in the supplementary material.

\subsection{Tag size and legibility}
\begin{figure}[t]
  \centering
  \includegraphics[width=0.49\linewidth]{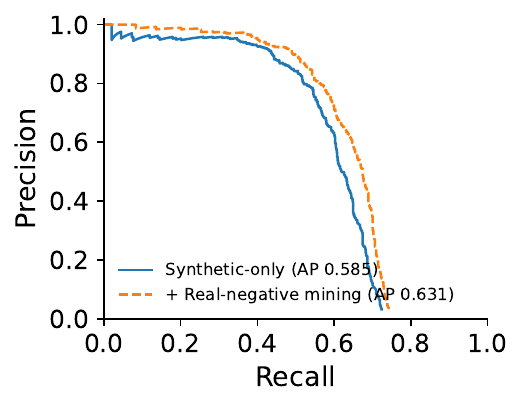}\hfill
  \includegraphics[width=0.49\linewidth]{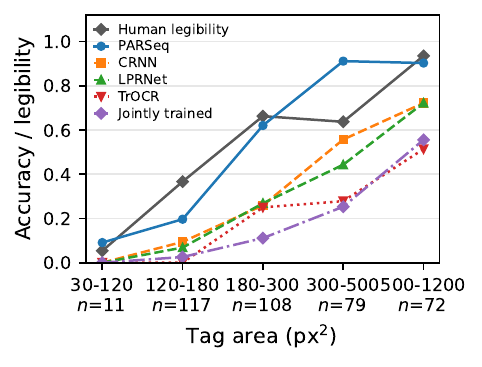}
   \caption{
   Left: precision--recall on the test set, using the best seed for each training configuration. Right: end-to-end reading accuracy by ground-truth tag area, with human legibility shown for comparison. Each bin's \(n\) counts the legible tags evaluated.}
   \label{fig:prcurve}
   \label{fig:size}
\end{figure}

Among human-legible tags larger than \(300\)\,px\(^2\), end-to-end reading accuracy is \(90.7\)\%. Across all annotated tags in this range, \(75.1\)\% are human-legible; because tag size is correlated with capture source in the pooled set, this fraction is not attributable to size alone (\cref{fig:size}). Based on these results, we recommend a minimum projected tag area of approximately \(300\)\,px\(^2\) for automated ear-tag reading under the studied imaging conditions. For the tags used in this study, this corresponds to roughly \(2.6\)\,mm/px.

\subsection{Tag localization and reading performance}
\modelname{} reads 61.3\% of the 387 human-legible tags end to end (62.5\% for the best seed). Tag localization achieves 58.2 AP at quadrilateral \(\text{IoU}=0.5\), with a mean corner error of 4.9\,px (\cref{tab:main}). Mining hard negatives from another camera view improves detection AP but not end-to-end reading accuracy (\cref{tab:main}).

We evaluate all readers on the same detected tag crops. PARSeq exceeds the other tested readers by 24-40 percentage points in end-to-end accuracy. It also achieves the highest accuracy using ground-truth tag corners (supplementary Table~4) and performs best in every size bin above \(120\)\,px\(^2\) (\cref{fig:size}).

\begin{table}[t]
\centering
\small %
\setlength{\tabcolsep}{4pt} %
\resizebox{\columnwidth}{!}{
\begin{tabular}{@{}lcccc@{}}
\toprule
Training data & Reads /387 (rate \%)\,\(\uparrow\) & Det.\ AP\,\(\uparrow\) & Corner err (px)\,\(\downarrow\) \\
\midrule
Synthetic-only & \textbf{237\(\pm\)4 (61.3\(\pm\)1.2\%)} & 58.2\(\pm\)3.3 & 4.92\(\pm\)0.37 \\
+ real-negative mining & 230\(\pm\)4 (59.4\(\pm\)0.9\%) & \textbf{61.3\(\pm\)1.5} & \textbf{4.75\(\pm\)0.03} \\
\bottomrule
\end{tabular}
}
\caption{Tag localization and reading performance on the test set. Reads counts human-legible ground-truth tags correctly read end to end. Detection AP is evaluated at quadrilateral \(\text{IoU}=0.5\). Results are mean \(\pm\) half-range over three training seeds.}
\label{tab:main}
\end{table}

\subsection{Tracking and identity performance}
\label{sec:tracking_results}
We evaluate identity against human annotations on two one-hour clips from different pens. The \emph{Pen~2 clip} (January 2025) contains 300 annotated frames and 2,700 ground-truth pig-instances with known tag identity. Its 30-minute subset contains 150 annotated frames and 1,349 instances and is used only to study the effect of clip length. The \emph{Pen~1 clip} (September 2025) uses a different pen, animal group, camera unit, and disjoint roster of nine animals; it also contains 300 annotated frames. All thresholds in \cref{sec:identity} were selected on Pen~2 and fixed before evaluating Pen~1. We evaluate \rosterID{} with SAM3, YOLOv11 paired with BoT-SORT or ByteTrack~\cite{bytetrack}, and our keypoint tracker. Only the association-margin signal in \cref{eq:margin} is tracker-specific; it is unavailable for trackers that do not expose their association costs. We reimplement the Psota \etal~\cite{psotasensors2020} baseline using our keypoint tracks and a tag classifier trained on synthetic data. We report track-level naming because it achieves higher HOTA and naming precision than per-frame naming in our experiments; both variants are evaluated in the supplement.

\begin{table}
  \centering
  \setlength{\tabcolsep}{4pt}
  \resizebox{\columnwidth}{!}{
  \begin{tabular}{llcccccc}
  \toprule
  Tracker & Identity & HOTA\(_{\text{raw}}\)\,\(\uparrow\) & HOTA\,\(\uparrow\) & IDF1\(_{\text{tag}}\)\,\(\uparrow\) & IDAcc\,\(\uparrow\) & Cov & Prec\,\(\uparrow\) \\
  \midrule
  SAM3                   & \rosterID{} & 77.1 & 91.7 & 96.2 & 94.9 & 96.2 & 98.7 \\
  YOLOv11 + BoT-SORT     & \rosterID{} & 42.9 & 79.3 & 87.1 & 84.9 & 89.4 & 94.9 \\
  YOLOv11 + ByteTrack    & \rosterID{} & 54.4 & 78.2 & 86.5 & 84.6 & 90.2 & 93.8 \\
  Keypoint               & \rosterID{} & 53.4 & \textbf{96.4} & \textbf{98.2} & \textbf{97.5} & 97.9 & \textbf{99.5} \\
  Keypoint               & \cite{psotasensors2020} & 53.4 & 65.2\(^\dagger\) & 51.3 & 51.3 & 98.7 & 52.0 \\
  \midrule
  SAM3                   & \rosterID{} & 72.6 & 65.8 & 73.7 & 71.2 & 83.7 & 85.0 \\
  YOLOv11 + BoT-SORT     & \rosterID{} & 38.0 & 57.0 & 67.0 & 64.6 & 81.3 & 79.4 \\
  YOLOv11 + ByteTrack    & \rosterID{} & 42.0 & 58.6 & 67.9 & 66.1 & 84.9 & 77.8 \\
  Keypoint               & \rosterID{} & 49.5 & \textbf{85.8} & \textbf{91.3} & \textbf{89.6} & 94.3 & \textbf{95.1} \\
  Keypoint               & \cite{psotasensors2020} & 49.5 & 49.1\(^\dagger\) & 31.5 & 31.5 & 95.8 & 32.8 \\
  \bottomrule
  \end{tabular}
  }
  \caption{
  \rosterID{} performance at the \emph{force} operating point on the Pen~2 clip (top) and the Pen~1 clip (bottom).
  HOTA\(_{\text{raw}}\) is the anonymous tracker alone, Cov the fraction of tagged ground-truth instances paired with a reported identity and Prec the fraction correct among those reported identities. SAM3~\cite{sam3} is off-the-shelf; YOLOv11~\cite{yolov11} and our keypoint detector are trained on pig data. \(^\dagger\)That method restores a fixed animal count before assigning identities, so this HOTA grades tracks of its own construction and is permutation-invariant.}
\label{tab:identity}
\end{table}

\begin{table}
  \centering
  \setlength{\tabcolsep}{3.5pt}
  \resizebox{\columnwidth}{!}{
  \begin{tabular}{lccccccc}
  \toprule
  Tracker & Named\,\(\uparrow\) & Prec.\,\(\uparrow\) & 2-way & 3-way & 4-way & \(\geq\)5 & Undet. \\
  \midrule
  SAM3                 & \textbf{91.9} & \textbf{99.8} & 1.7 & 0.6 & 0.1 & 4.9 & 0.7 \\
  YOLOv11 + BoT-SORT   & 86.8 & 95.9 & 5.8 & 0.8 & 0.1 & 4.5 & 2.1 \\
  YOLOv11 + ByteTrack  & 86.1 & 96.8 & 5.7 & 0.7 & 0.5 & 6.0 & 1.1 \\
  Keypoint             & 86.0 & 99.6 & 7.6 & 3.0 & 1.2 & 0.2 & 2.0 \\
  \midrule
  SAM3                 & \textbf{76.0} & 96.2 & 4.2 & 2.5 & 6.2 & 10.3 & 0.8 \\
  YOLOv11 + BoT-SORT   & 68.0 & \textbf{99.7} & 9.1 & 5.6 & 1.7 & 14.1 & 1.5 \\
  YOLOv11 + ByteTrack  & 68.3 & 92.8 & 6.1 & 12.5 & 7.5 & 4.1 & 1.5 \\
  Keypoint             & 59.3 & \textbf{99.7} & 7.8 & 12.0 & 12.6 & 4.0 & 4.3 \\
  \bottomrule
  \end{tabular}
  }
  \caption{\rosterID{} performance at the \emph{abstain} point on Pen~2 (top) and Pen~1 (bottom). All values are percentages. Named, candidate-set size categories, and Undet. sum to 100\% before rounding; Undet. indicates no accepted spatial pairing. The Psota \etal~\cite{psotasensors2020} baseline has no corresponding abstain point and is omitted.}
  \label{tab:ambiguity}
\end{table}

\paragraph{Association performance.} \rosterID{} improves HOTA in seven of eight tracker--clip combinations (\cref{tab:identity}). The exception is SAM3 on Pen~1, where HOTA decreases from 72.6 to 65.8. With the keypoint tracker, HOTA increases from 53.4 to 96.4 on Pen~2 and from 49.5 to 85.8 on Pen~1; IDF1\(_{\mathrm{tag}}\) reaches 98.2 and 91.3, respectively.

\paragraph{Why joint assignment helps.} An identity switch can place reads from two animals within one tracker trajectory. \rosterID{} identifies the tracklets on either side of the switch separately rather than forcing this mixed evidence into one identity decision. It also gives higher IDF1\(_{\mathrm{tag}}\) than the forward--backward aggregation of Psota \etal~\cite{psotasensors2020} on both clips. The Psota baseline achieves high coverage, but its tracks sometimes switch between pigs, reducing naming precision. For the keypoint tracker, removing the association-margin signal reduces HOTA and force-point precision; the ablation is reported in the supplement.

\begin{figure*}[!t]
  \centering
\includegraphics[width=\linewidth]{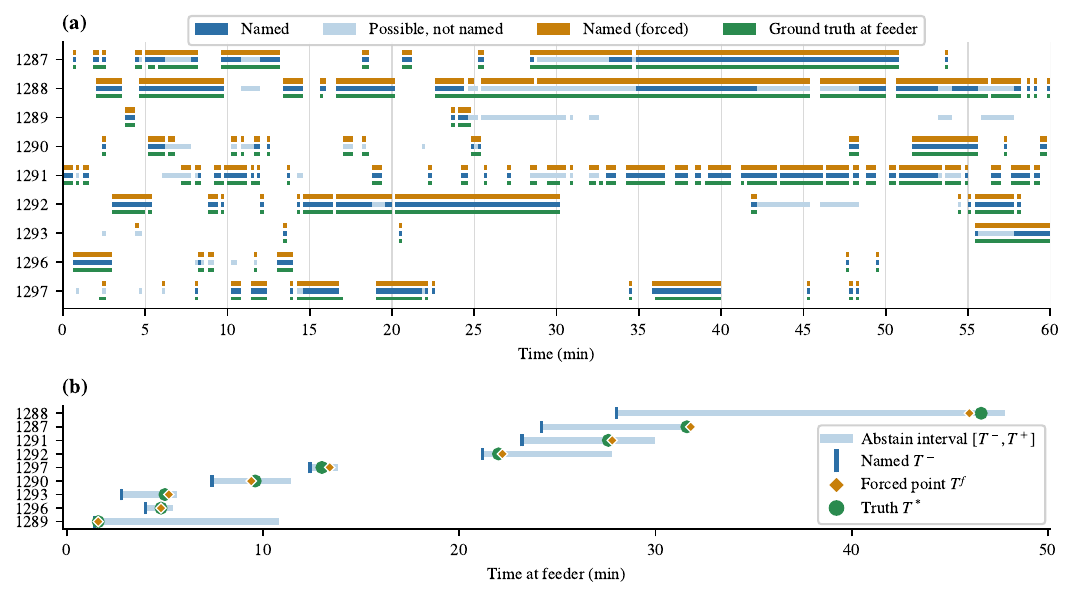}
   \caption{
   Feeder dwell time with ambiguity over the Pen~2 clip (keypoint tracker). \textbf{(a)}~Wall-clock timeline: per pig, the \emph{abstain} ribbon is dark blue where \rosterID{} identified the pig at the feeder and light where the pig is only in its candidate set; the \emph{force} ribbon above identifies the pig in every frame; the green line is ground truth. \textbf{(b)}~Per-pig feeder time: the abstention interval \([T^-,T^+]\) of \cref{eq:feedertime}, which the force operating point collapses to \(T^f\) (diamond).}
   \label{fig:feeder}
\end{figure*}

\paragraph{Abstention across clips.} Named coverage is lower on Pen~1 than on Pen~2 for all four trackers. With the keypoint tracker, it decreases from 86.0\% on Pen~2 to 59.3\% on Pen~1, while precision remains 99.6\% and 99.7\%, respectively. Most of this coverage loss appears as candidate sets with two or more identities rather than unmatched instances.

Lower Pen~1 coverage coincides with greater fragmentation and more detections on tracklets with no positive tag evidence after the vote floor, as examined in the supplement. SAM3 has the highest Named coverage on both clips, consistent with its fewer, longer tracklets: one identity decision covers more detections.

\paragraph{Sensitivity and runtime.} On Pen~2 keypoint tracks, increasing the cut threshold from 10 to 20 leaves force-point HOTA nearly unchanged (96.32--96.41), while abstain-point Named coverage decreases from 86.0\% to 76.6\%. The continuity-edge scale and vote floor show similar HOTA plateaus (supplementary Table~10). Windowing reduces the stability-test solve time from 205 to 26 seconds.

\subsection{Application}
On Pen~2, the force-point estimate of per-animal feeder time has a mean absolute error of \(0.22\) minutes. At the abstain point, candidate sets provide feeder-time bounds (\cref{eq:feedertime}) that contain the true values for all nine animals (\cref{fig:feeder}).

\subsection{Limitations}
\label{sec:limitations}
Our evaluation uses two one-hour clips, each containing nine pigs. Parameters were selected on Pen~2 and held fixed for Pen~1. The clips differ in pen, animal group, camera unit, and recording date, but use the same camera model, resolution, and breed. The results therefore do not establish performance under different camera heights, housing configurations, breeds, or larger rosters. The 30-minute Pen~2 sequence is a subset of the full hour, not an independent evaluation clip. Identity annotations are spaced approximately 12 seconds apart, so brief identity switches between annotated frames may be missed. We also omit appearance-based re-identification~\cite{ODO202589,COMPTE2025128466}
although this could be added.

Identification depends on legible tag reads. Folded ears, edge-on tags, and motion blur can produce long intervals without reliable identity evidence. A confident tracker error within such an interval may remain undetected. The bounding-box trackers are also limited to motion-based track division because they do not expose the assignment costs used by the keypoint tracker.

For bounding-box trackers, tag attribution relies on containment because ear locations are unavailable. A tag may fall outside the box for the pig with that tag and inside only a neighboring pig's box, causing incorrect attribution. Future work could evaluate SAM3 masks for attribution and keypoint prompts for segmentation. CoTracker3~\cite{karaev2025cotracker3} could also be evaluated for joining tracklets across crossings.

\rosterID{} assumes that the complete pen roster is known. It assigns identities from the supplied roster but does not explicitly model animals entering or leaving the pen. \rosterID{} is offline because it uses evidence from the full clip.

The force output combines identities reported at the abstain point with assignments from a separate solve. Although each solve enforces exclusivity, their combined output can assign the same identity to simultaneous detections. The abstain output retains these conflicts as ambiguity.

Adapting \modelname{} to another tag design requires modifying the procedural tag template and retraining the localizer, but does not require manually labeled images from the target deployment.

\section{Conclusion}
\label{sec:conclusion}

This work addresses the problem of obtaining continuous animal identification for group-housed swine from an overhead camera.  Our offline system assigns unique ear tag identities to anonymous animal tracklets from intermittent ear tag reads. \modelname{} combines a tag localizer trained on synthetic images with a pretrained reader, and requires no manually labeled ear-tag training images from the target deployment. \rosterID{} performs joint ID assignment from a fixed roster, improving tracking performance while preserving identity ambiguities. These candidate ID sets support bounds on per-animal activities, such as feeder time.

\section{Acknowledgment}
\label{sec:ack}
Support from USDA awards 2022-67021-37858 and 2021-67021-34150.

{
    \small
    \bibliographystyle{ieeenat_fullname}
    \bibliography{main}
}

\raggedbottom

\section{Supplementary Material}

\subsection{Tag localization and reading}
\label{sec:supp_reads}

\begin{figure*}[t]
  \centering
  \includegraphics[width=\linewidth,trim=106bp 6bp 84bp 6bp,clip]{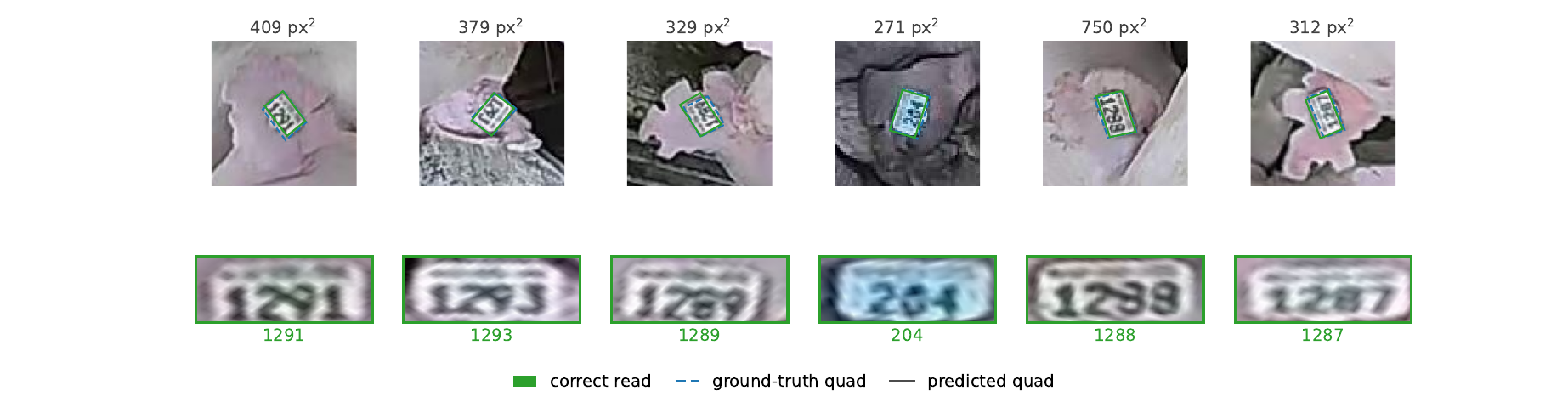}\\
  {\small (a) correct reads}\\[6pt]
  \includegraphics[width=\linewidth,trim=106bp 6bp 84bp 11bp,clip]{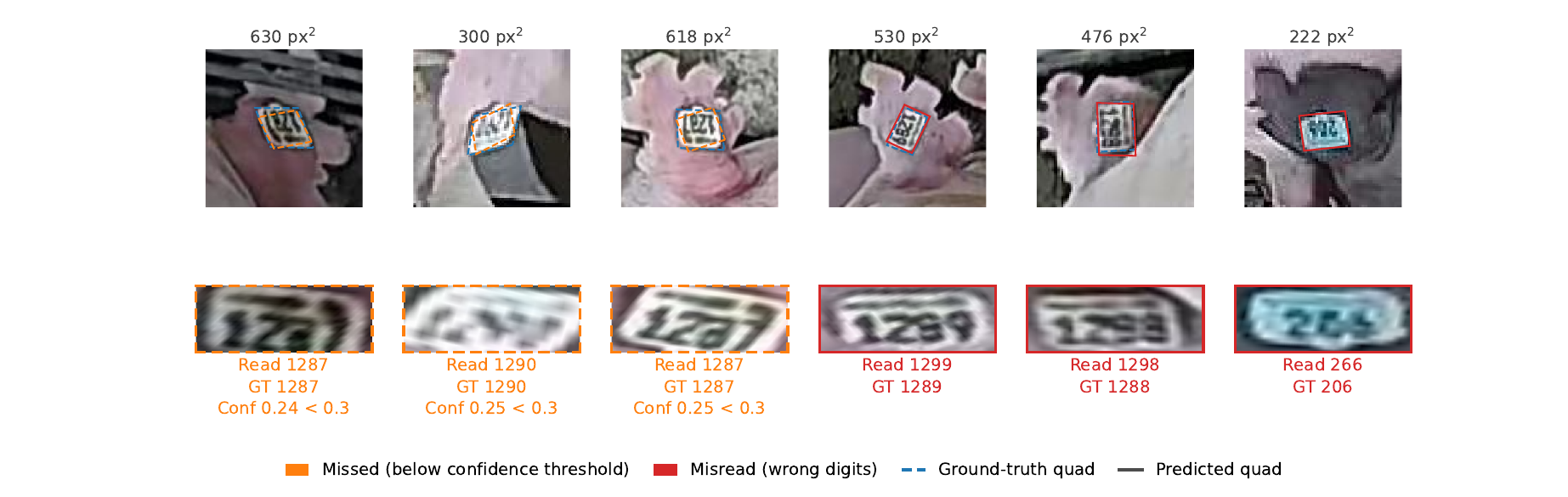}\\[1pt]
  {\small (b) failure modes: detections rejected by the confidence threshold and incorrect transcriptions}
  \caption{Tag localization and reading on the real test set. Each example shows the ground-truth quadrilateral (blue dashed), predicted quadrilateral (solid), tag area, and rectified reader crop. \emph{Green} marks a correct read, \emph{orange} a detection below the confidence threshold, and \emph{red} an incorrect read.}
  \label{fig:read_examples}
\end{figure*}

\paragraph{Tag localization.}
\Cref{fig:read_examples} shows examples of tag localization and reading by \modelname{} on the real test set. The examples show why \rosterID{} treats individual reads as sparse, noisy evidence rather than final identity decisions.

\paragraph{Failure modes.} The bottom row shows the two main failures: detections rejected by the confidence threshold and incorrect transcriptions. In the first three examples, the tag is localized and read correctly but falls below the deployed \(0.3\) confidence threshold (orange dashed quadrilateral; confidence \(0.24\)--\(0.25\)). In the remaining examples, the tag is localized but one digit is transcribed incorrectly, such as \(1289\!\to\!1299\) or \(206\!\to\!266\) (red). Pooling reads over a tracklet and allowing abstention reduce the effect of an isolated error (\cref{sec:identity}).

\paragraph{Tag reading.}
\Cref{tab:baselines} reports recognition accuracy using annotated tag corners and end-to-end accuracy using detected corners. PARSeq performs best in both settings. This comparison uses one localizer checkpoint, whereas the 61.3\% result in \cref{tab:main} averages three localizer seeds. Our CRNN and LPRNet reimplementations are trained on synthetic crops, with GroupNorm instead of BatchNorm. We use the compact LPRNet variant without its multi-scale global-context container because it performed better at the same training budget.

\begin{table}[ht]
  \centering
  \resizebox{\columnwidth}{!}{
  \begin{tabular}{@{}lcc@{}}
  \toprule
  Reader & Acc. GT corners (\%)\,\(\uparrow\) & Acc.\ E2E (\%)\,\(\uparrow\) \\
  \midrule
  PARSeq~\cite{parseq} & \textbf{61.5} & \textbf{58.9} \\
  LPRNet~\cite{lprnet} & 50.1 & 32.0 \\
  CRNN~\cite{crnn} & 50.6 & 34.9 \\
  TrOCR-base-printed~\cite{trocr} & 21.2 & 22.2 \\
  Jointly trained Transformer & 20.9 & 19.4 \\
  \bottomrule
  \end{tabular}
  }
  \caption{Reader accuracy on 387 human-legible tags spanning \(30\)--\(1200\)\,px\(^2\). End-to-end results use the same fixed detector checkpoint for all readers.}
  \label{tab:baselines}
\end{table}

\begin{figure*}[t]
  \centering
  \includegraphics[width=\linewidth]{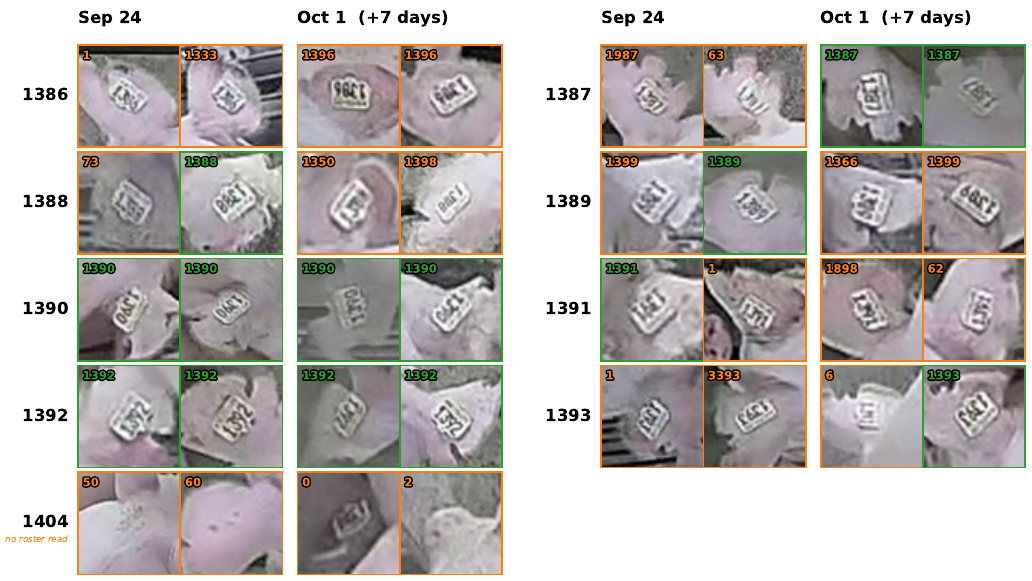}
  \caption{Representative ear-tag crops from September~24 and October~1. We show two crops per animal from each date. Tag reads are \textcolor{readaccept}{green} when they match the assigned track identity and \textcolor{readmissed}{orange} otherwise. \rosterID{} also identifies the pig with the missing ear tag as \(1404\) in both clips.}
  \label{fig:longitudinal}
\end{figure*}

\begin{figure*}[t]
  \centering
  \includegraphics[width=\linewidth]{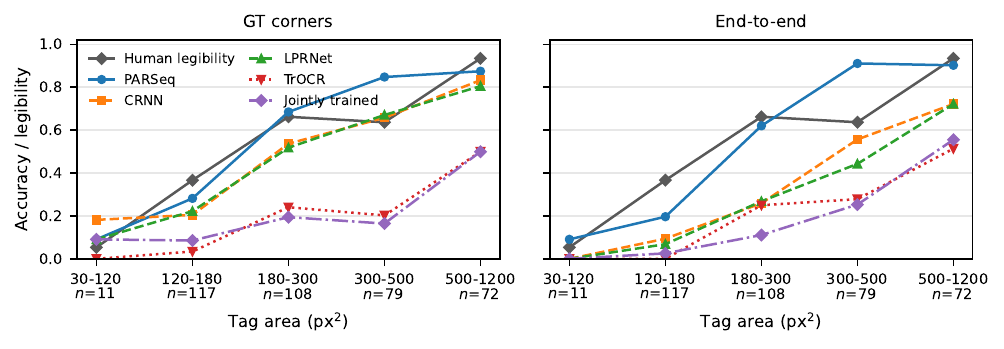}
  \caption{Reader accuracy by ground-truth tag area over the same \(387\) human-legible tags as \cref{tab:baselines}. Left: crops rectified from ground-truth corners. Right: end-to-end results using predicted corners. The bin count \(n\) gives the number of legible tags scored in both panels. Human legibility is computed over all annotated tags in each bin (\(n_{\text{readable}}/n_{\text{all}}\)). Below \(180\)\,px\(^2\), only 128 of 524 annotated tags are legible; reader accuracy excludes the remaining tags, whereas detection evaluation does not.}
  \label{fig:readsize}
\end{figure*}

\paragraph{Tag size.} Reader accuracy depends strongly on tag area (\cref{fig:readsize}). Among the \(387\) legible tags, \(128\) are smaller than \(180\)\,px\(^2\); no reader exceeds \(29\%\) accuracy in this range. Accuracy increases with size, reaching \(88\%\) for PARSeq above \(500\)\,px\(^2\). PARSeq has the highest reading accuracy in every bin above \(120\)\,px\(^2\). The pooled accuracy therefore reflects the tag-size distribution of this test set.

Relative to ground-truth corners, predicted corners reduce PARSeq accuracy below \(300\)\,px\(^2\) and improve it above \(300\)\,px\(^2\). Overall accuracy nevertheless decreases from \(61.5\%\) to \(58.9\%\). CRNN and LPRNet, which are trained only on exact-corner crops, do not show the large-tag gain; their end-to-end accuracy is \(16\)--\(18\) percentage points lower than with ground-truth corners.

\paragraph{Video demonstrations.}
The 46-second excerpt \textit{2483\_identity\_demo\_2x.mp4} overlays the keypoint tracks with either a reported identity or the retained candidate set. The five-minute excerpt \textit{2483\_feeder\_demo\_2x.mp4} shades the feeder region and reports running lower and upper dwell-time bounds. Both videos use the one-hour Pen~2 clip and play at twice the original speed.

\subsection{Ear-tag read availability}
\label{sec:supp_read_availability}
\begin{figure*}[t]
  \centering
  \includegraphics[width=\linewidth]{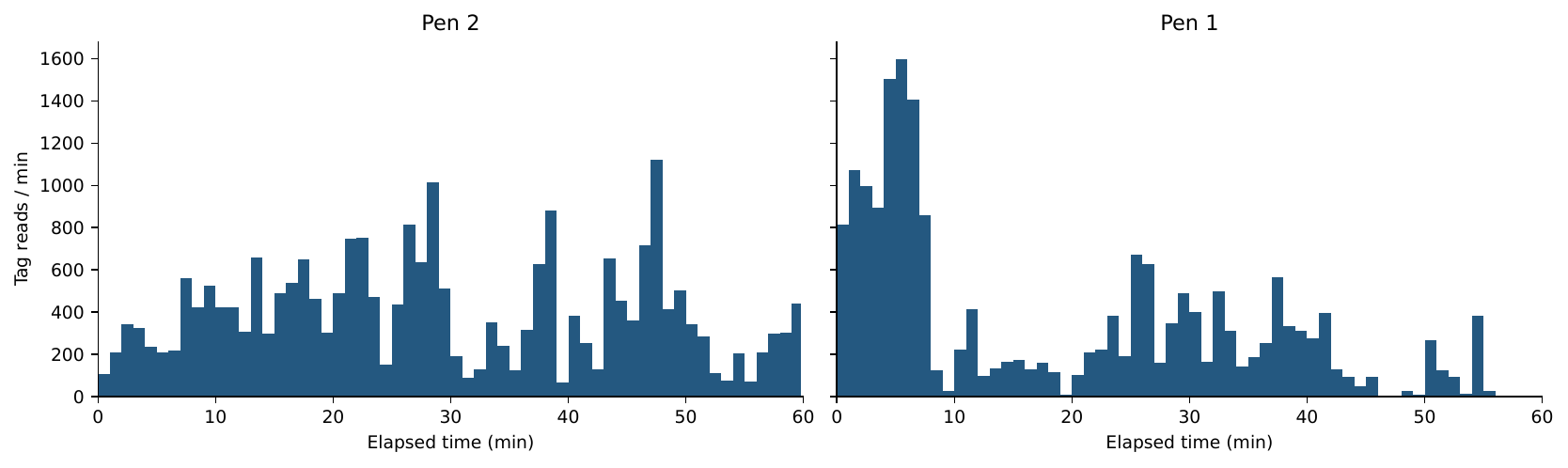}\\[2pt]
  {\small (a) temporal distribution}\\[6pt]
  \includegraphics[width=\linewidth]{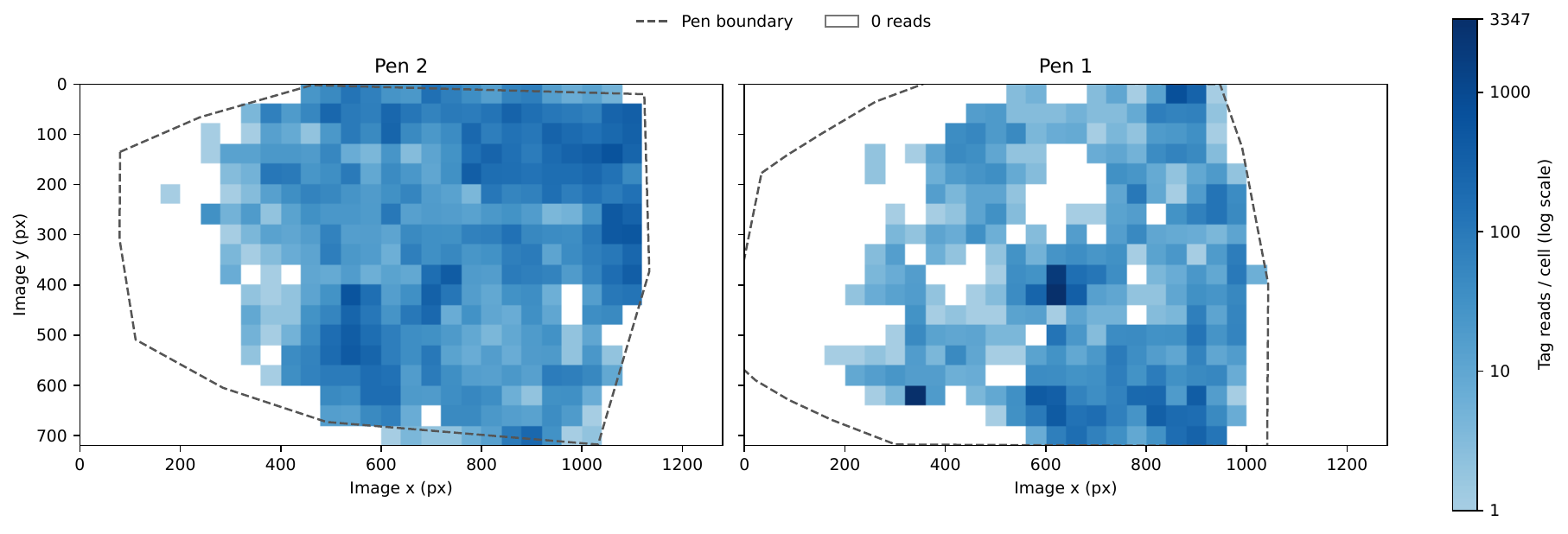}\\[2pt]
  {\small (b) spatial distribution}
  \caption{Ear-tag read availability on Pen~2 and Pen~1. \textbf{(a)} Reads per minute in one-minute intervals. \textbf{(b)} Read counts in logarithmic scale on a \(32\!\times\!18\) image grid with white indicating zero reads and dashed gray lines denoting pen boundaries. Spatial counts are not adjusted for animal occupancy.}
  \label{fig:read_distributions}
\end{figure*}

\begin{figure*}[t]
  \centering
  \includegraphics[width=\linewidth]{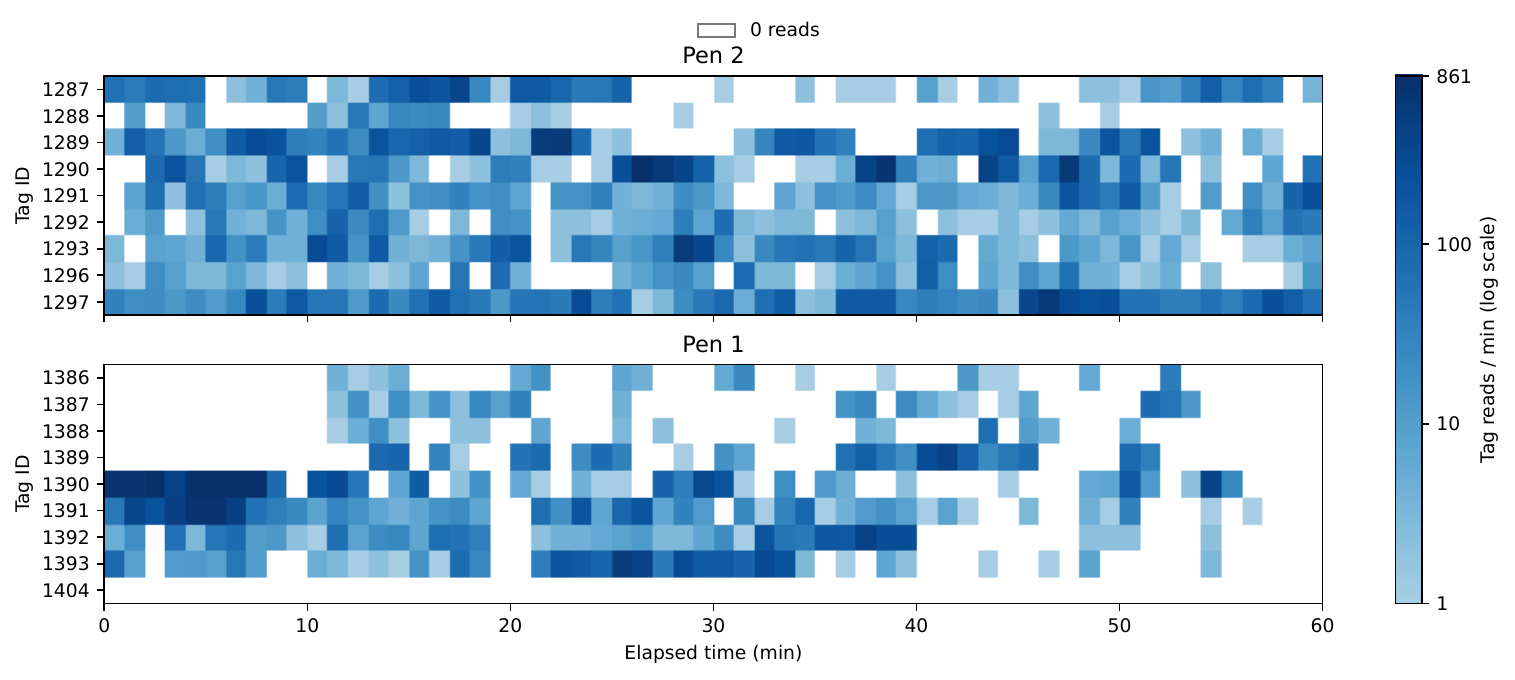}
  \caption{Ear-tag reads per minute by recognized tag ID on Pen~2 and Pen~1 in logarithmic scale. Each cell represents one minute with zero reads shown in white.}
  \label{fig:read_timelines}
\end{figure*}

We count ear-tag reads inside the pen that match an ID in the pen roster, including repeated reads in consecutive frames. \Cref{fig:read_distributions} shows their temporal and spatial distributions, and \cref{fig:read_timelines} groups reads by recognized tag ID.

\subsection{Identification seven days later}
\label{supp:longitudinal}

To test whether our system can identify the same pigs seven days later, we apply \rosterID{} independently to one-hour clips from September~24 and October~1. Both clips show the same nine pigs in Pen~1, recorded with the same camera at the same time of day. \rosterID{} assigns all nine roster identities in both clips, including ID \(1404\) to the pig whose ear tag was missing (\cref{fig:longitudinal}).

The later clip lacks ground-truth identity annotations, so we compare tag reads with the identities assigned to their tracks. We consider only reads that match a roster ID and tracks assigned an identity. The read ID matches the assigned track ID in 96.5\% of these reads on September~24 and 97.3\% on October~1.

\subsection{Tag localizer ablations}
\label{supp:synthabl}
\paragraph{Synthetic augmentations.}
Augmentations that reproduce camera degradation have the largest effects in \cref{tab:synthabl}. Motion blur is the most important single augmentation, followed by unsharp masking and JPEG compression.

Removing any one appearance augmentation---mud, shadows, lighting gradients, photometric jitter, or histogram warping---produces changes within the variation across seeds. These augmentations may still have a cumulative effect that a one-at-a-time ablation cannot measure. Removing tag shadows gives the highest AP (\(62.4\)) but two fewer correct reads; we retain shadows because model selection uses end-to-end reading rather than detection AP alone.

\begin{table}
  \centering
  \resizebox{\columnwidth}{!}{%
    \begin{tabular}{@{}lcc@{}}
    \toprule
    Synthesis pipeline & Reads (rate)\,\(\uparrow\) & Det.\ AP\,\(\uparrow\) \\
    \midrule
    Full configuration & 237\(\pm\)4 (61.3\(\pm\)1.2\%) & 58.2\(\pm\)3.3 \\
    \midrule
    -- tag mud occlusion & 231\(\pm\)8 (59.6\(\pm\)2.2\%) & 58.8\(\pm\)4.9 \\
    -- tag shadow & 235\(\pm\)2 (60.6\(\pm\)0.4\%) & 62.4\(\pm\)2.3 \\
    -- per-tag defocus blur & 235\(\pm\)11 (60.7\(\pm\)2.8\%) & 57.4\(\pm\)3.1 \\
    -- background CLAHE/hist.\ eq. & 243\(\pm\)4 (62.7\(\pm\)0.9\%) & 59.8\(\pm\)2.0 \\
    -- unsharp masking & 220\(\pm\)6 (56.9\(\pm\)1.7\%) & 49.9\(\pm\)1.5 \\
    -- lighting gradient & 241\(\pm\)2 (62.2\(\pm\)0.5\%) & 60.4\(\pm\)2.7 \\
    -- brightness/contrast/gamma & 241\(\pm\)2 (62.4\(\pm\)0.6\%) & 59.8\(\pm\)1.5 \\
    -- histogram warp & 237\(\pm\)8 (61.2\(\pm\)2.1\%) & 58.9\(\pm\)3.1 \\
    -- Gaussian noise & 236\(\pm\)4 (60.9\(\pm\)0.9\%) & 61.9\(\pm\)1.4 \\
    -- motion blur & 204\(\pm\)2 (52.8\(\pm\)0.6\%) & 40.6\(\pm\)2.6 \\
    -- JPEG compression & 227\(\pm\)8 (58.7\(\pm\)2.2\%) & 54.3\(\pm\)3.6 \\
    \bottomrule
    \end{tabular}}
  \caption{Synthetic-augmentation ablation, removing one augmentation at a time. Values are mean \(\pm\) half-range across three seeds.}
  \label{tab:synthabl}
\end{table}

\paragraph{Model components.}
The model-level changes in \cref{tab:ablation} are smaller. BatchNorm gives lower mean read rate and AP than GroupNorm, while removing heatmap dilation gives higher means; both differences remain within the variation across seeds. Reducing the peak-extraction window leaves the displayed read count unchanged and changes mean AP from \(58.2\) to \(58.1\).

\begin{table}
  \centering
  \resizebox{\columnwidth}{!}{
  \begin{tabular}{@{}lcc@{}}
  \toprule
  Configuration & Reads (rate)\,\(\uparrow\) & Det.\ AP\,\(\uparrow\) \\
  \midrule
  Full configuration & 237\(\pm\)4 (61.3\(\pm\)1.2\%) & 58.2\(\pm\)3.3 \\
  \midrule
  -- dilated heatmap head (\(d{=}4 \to 1\)) & 243\(\pm\)4 (62.9\(\pm\)0.9\%) & 60.5\(\pm\)1.7 \\
  GN \(\to\) BN backbone & 233\(\pm\)6 (60.2\(\pm\)1.6\%) & 54.1\(\pm\)3.7 \\
  \(7{\times}7\) peak NMS \(\to\) \(3{\times}3\) & 237\(\pm\)4 (61.3\(\pm\)1.2\%) & 58.1\(\pm\)3.3 \\
  \bottomrule
  \end{tabular}
  }
  \caption{Single-component ablations. Values are mean \(\pm\) half-range across three seeds.}
  \label{tab:ablation}
\end{table}

\subsection{Keypoint detection evaluation}
\label{supp:pose_evaluation}
\label{supp:pose_results}

We evaluate the keypoint detector on 299 overhead frames containing 2,508 pig instances. The frames were recorded at our facility using animals not seen during training.

We evaluate localization independently of tracking and identity using COCO Object Keypoint Similarity (OKS) Average Precision (AP) and Average Recall (AR)~\cite{lin2014microsoftCOCO}, Percentage of Correct Keypoints (PCK) at three normalized distance thresholds, Mean Pixel Error (MPE), and Normalized Mean Error (NME) relative to the ground-truth animal bounding-box diagonal. Because DEKR is a bottom-up model, we match predicted and annotated instances by OKS-based Hungarian assignment; ground-truth boxes otherwise serve only as scale references.

\Cref{tab:pose} reports \(94.60\%\) OKS AP, \(99.37\%\) PCK at a \(0.10\) normalized threshold, and a mean pixel error of \(6.12\)~px.

\begin{table}[t]
  \centering
  \small
  \setlength{\tabcolsep}{5pt}
  \begin{tabular}{@{}lr@{\hspace{2.2em}}lr@{}}
    \toprule
    Metric & Value & Metric & Value \\
    \midrule
    AP & 94.60 & PCK\(_{0.05}\) & 91.12 \\
    AP\(_{50}\) & 98.85 & PCK\(_{0.10}\) & 99.37 \\
    AP\(_{75}\) & 97.83 & PCK\(_{0.20}\) & 99.94 \\
    AR & 95.98 & AUC & 96.28 \\
    AR\(_{50}\) & 99.07 & MPE (px) & 6.12 \\
    AR\(_{75}\) & 98.29 & NME & 0.0185 \\
    \bottomrule
  \end{tabular}
  \caption{Swine keypoint detection on 299 frames containing 2,508 animal instances and five keypoints per animal. AP, AR, PCK, and AUC are percentages.}
  \label{tab:pose}
\end{table}

\subsection{\rosterID{} and intermediate outputs}
\label{sec:supp_ambig}
\rosterID{} constructs the abstain output in three stages (\cref{sec:identity}):
\begin{enumerate}[leftmargin=*,nosep]
  \item The initial joint solve assigns an identity to a tracklet or leaves it unassigned. For each assigned tracklet, the stability test forbids that identity and re-solves its window. A stability commit is made if this lowers the objective by at least \(\gamma\). Otherwise, the initial identity and those returned by near-optimal re-solves form the candidate set, capped at four identities. If a re-solve leaves the tracklet unassigned, the search stops, and the candidate set contains the animal IDs found so far.
  \item Starting from stability commits, roster exclusion removes an identity from co-present, spatially separate tracklets. When exclusion leaves one identity without creating a conflict, the method reports that identity and propagates its exclusion. A tracklet with no candidate from the stability stage begins with the full roster.
  \item For each unresolved tracklet, the method intersects the stability candidates with the identities left by roster exclusion. If one candidate remains, it is reported as the identity unless that would duplicate an identity on a temporally overlapping tracklet. This final singleton reporting step is not propagated and does not trigger another optimization.
\end{enumerate}

\Cref{tab:supp_identity_stages} counts tracklets with a reported identity or candidate set after each stage.

\begin{table}[t]
  \centering
  \small
  \resizebox{\columnwidth}{!}{%
  \begin{tabular}{@{}lrrrr@{}}
    \toprule
    Stage & Reported ID & \(0\) cand. & \(1\) cand. & \(\geq2\) cand. \\
    \midrule
    \multicolumn{5}{@{}l}{\emph{Pen~2}} \\
    Stability tests & 155 & 80 & 177 & 195 \\
    After roster exclusion & 176 & 0 & 173 & 258 \\
    Reported output & 328 & 0 & 21 & 258 \\
    \midrule
    \multicolumn{5}{@{}l}{\emph{Pen~1}} \\
    Stability tests & 162 & 229 & 189 & 754 \\
    After roster exclusion & 172 & 0 & 190 & 972 \\
    Reported output & 352 & 0 & 10 & 972 \\
    \bottomrule
  \end{tabular}%
  }
  \caption{Tracklet states after each stage of abstain-output construction. Candidate
  counts exclude the unassigned outcome, which is supported for 392/607 Pen~2 and
  746/1334 Pen~1 tracklets.}
  \label{tab:supp_identity_stages}
\end{table}

\subsection{SAM3 configuration and example outputs}
\label{sec:supp_contrast}

\paragraph{SAM3 configuration.} We run SAM3 using the SAM3.1 multiplex checkpoint in 600-frame windows (40 seconds at 15 fps). Each window starts with the text prompt ``pig.'' SAM3 track IDs are preserved within each window. Across adjacent windows, we link tracks by greedily matching masks in the previous window's last frame to those in the next window's first frame. Matching is one-to-one and requires mask IoU \(\geq0.3\).

We convert each mask into a bounding box enclosing its largest connected component. Empty masks and components larger than 20\% of the image are discarded. Boxes are kept when their centers lie inside the pen polygon.

\begin{figure*}[t]
  \centering
  \begin{minipage}[t]{0.49\linewidth}
    \centering
    \includegraphics[width=\linewidth]{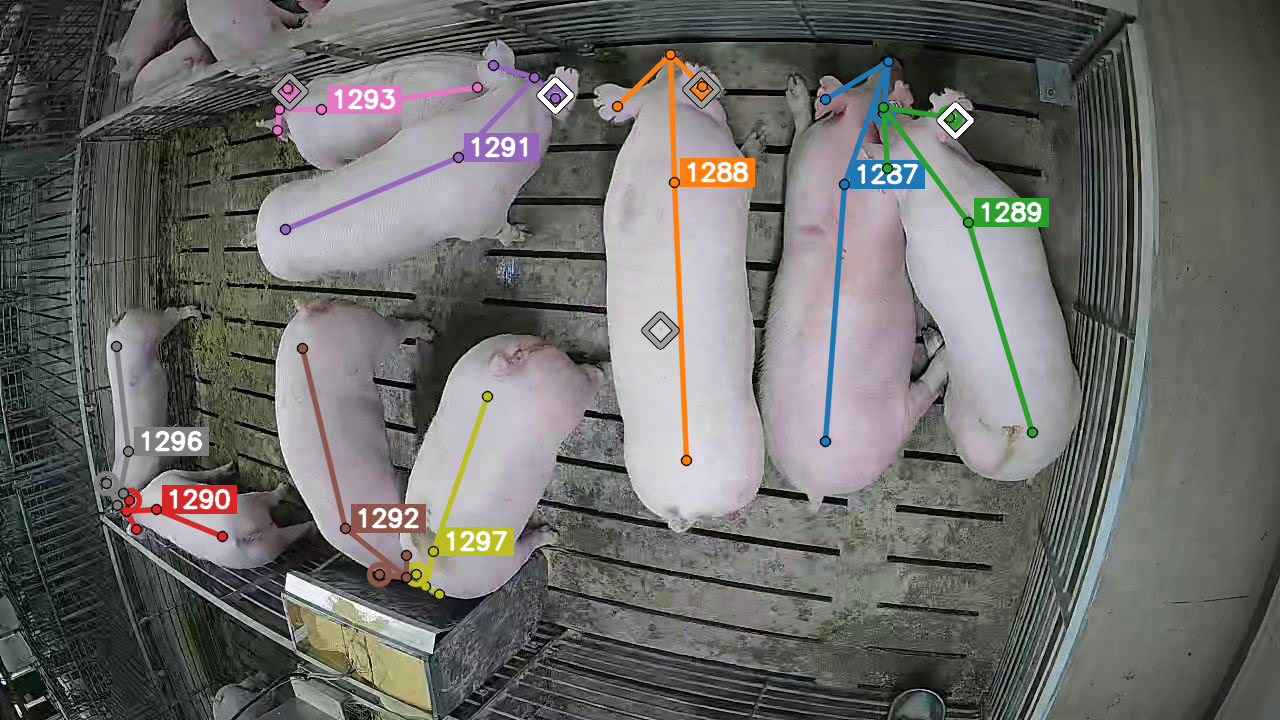}\\[2pt]
    {\small (a) keypoint tracker (ours)}
  \end{minipage}\hfill
  \begin{minipage}[t]{0.49\linewidth}
    \centering
    \includegraphics[width=\linewidth]{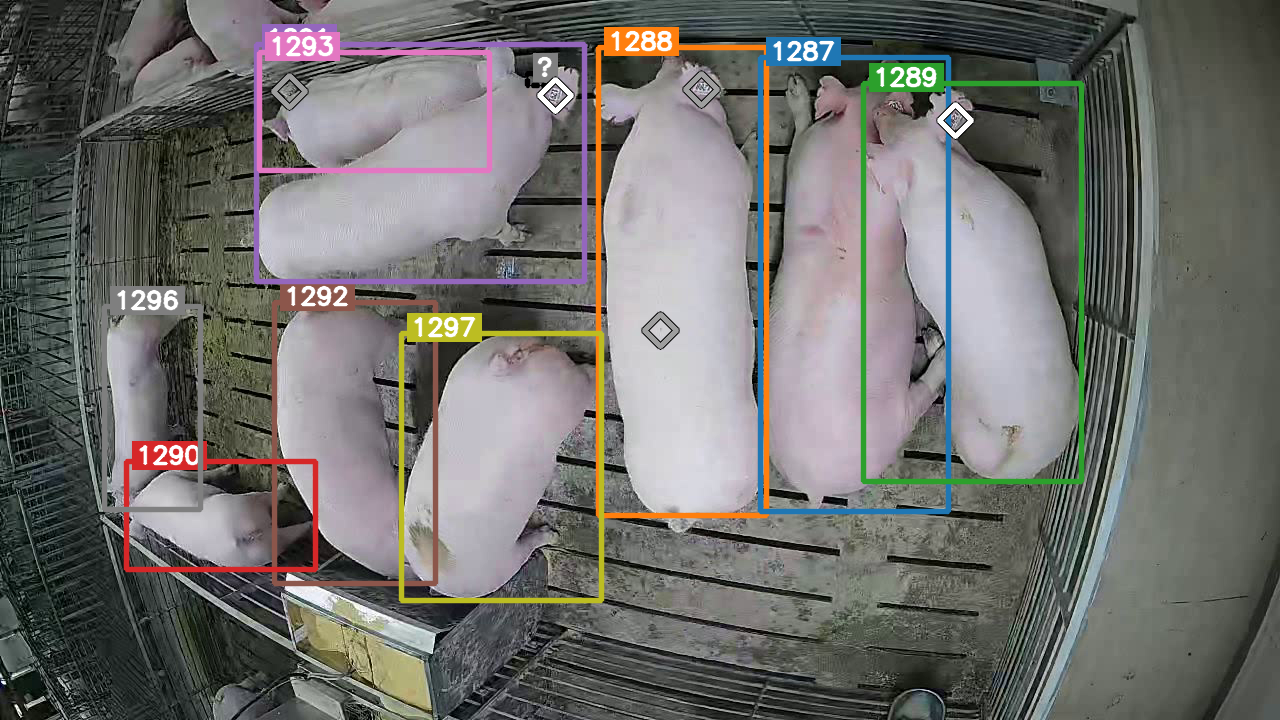}\\[2pt]
    {\small (b) SAM3 tracker}
  \end{minipage}
  \\[5pt]
  \includegraphics[width=0.78\linewidth]{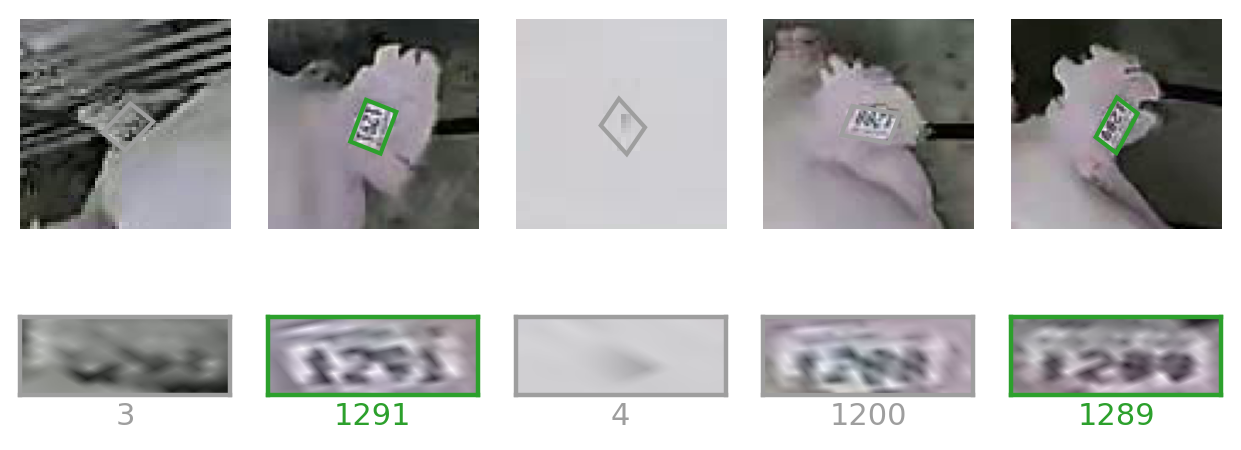}\\[2pt]
  {\small (c) tag reads from the same frame}
  \caption{Tracker outputs and tag reads in the same frame. \textbf{(a)} Keypoint tracks shown as pose skeletons. \textbf{(b)} SAM3 bounding boxes, including a spurious detection marked by a dashed black box and ``?''. Colors and ID labels show assigned roster identities, and white diamonds mark detected tag locations. \textbf{(c)} Tag crops and their reads. \textcolor{readaccept}{Green} marks reads that match the roster, and \textcolor{readreject}{gray} marks reads rejected for insufficient length or no roster match.}
  \label{fig:tracker_contrast}
\end{figure*}

\Cref{fig:tracker_contrast} shows \rosterID{}'s identity assignments using keypoint and SAM3 tracks in the same frame. Only two of the five tag reads match the roster, yet \rosterID{} assigns identities to all nine pigs using evidence from the clip. SAM3's additional detection remains unidentified.

\subsection{Comparison to prior tag-based identification}
\label{sec:supp_psota}

Both methods use the same input keypoint tracks. The Psota \etal~\cite{psotasensors2020} baseline reconstructs one continuous track per animal, interpolating positions where detections are missing. We evaluate its identity-assignment procedure with our tag reads and with a reimplementation of its tag classifier (\cref{tab:psota}). The classifier predicts one class per roster identity, so we train it separately for each pen roster using synthetic data.

Psota \etal~\cite{psotasensors2020} aggregate identity evidence across the clip using the forward-backward algorithm, then assign identities in each frame using Hungarian assignment. We compare this per-frame rule with a track-level variant that assigns one identity to each reconstructed track. The 30-minute comparison uses a subset of the Pen~2 clip. Results using the reimplemented classifier are averaged over three training seeds, with reported score standard deviations no greater than \(2.2\) points.

\begin{table}[t]
  \centering
  \resizebox{\columnwidth}{!}{
  \begin{tabular}{@{}lcccc@{}}
  \toprule
  Assignment method & HOTA\,\(\uparrow\) & IDF1\(_{\text{tag}}\)\,\(\uparrow\) & IDAcc\,\(\uparrow\) & Wrong\,\(\downarrow\) \\
  \midrule
  \multicolumn{5}{@{}l@{}}{\emph{Pen 2, 30 minutes}} \\
  \quad forward--backward, track-level & 61.2 & 36.5 & 36.6 & 62.9\% \\
  \quad forward--backward, per-frame   & 26.3 & 21.0 & 21.1 & 78.6\% \\
  \quad \rosterID{}        & \textbf{93.6} & \textbf{96.8} & \textbf{95.7} & \textbf{1.30\%} \\
  \midrule
  \multicolumn{5}{@{}l@{}}{\emph{Pen 2, one hour}} \\
  \quad forward--backward, track-level & 65.2 & 48.7 & 48.7 & 50.6\% \\
  \quad forward--backward, per-frame   & 26.0 & 19.6 & 19.6 & 80.1\% \\
  \quad \emph{reimplemented classifier}, track-level & 65.2 & 51.3 & 51.3 & 48.0\% \\
  \quad \emph{reimplemented classifier}, per-frame   & 29.8 & 27.9 & 27.9 & 71.7\% \\
  \quad \rosterID{}        & \textbf{96.4} & \textbf{98.2} & \textbf{97.5} & \textbf{0.45\%} \\
  \midrule
  \multicolumn{5}{@{}l@{}}{\emph{Pen 1, one hour (different pen, batch, camera and date)}} \\
  \quad forward--backward, track-level & 49.1 & 13.1 & 13.1 & 86.4\% \\
  \quad forward--backward, per-frame   & 25.7 & 18.9 & 18.9 & 80.3\% \\
  \quad \emph{reimplemented classifier}, track-level & 49.1 & 31.5 & 31.5 & 67.2\% \\
  \quad \emph{reimplemented classifier}, per-frame   & 24.9 & 18.9 & 18.9 & 80.3\% \\
  \quad \rosterID{}        & \textbf{85.8} & \textbf{91.3} & \textbf{89.6} & \textbf{4.91\%} \\
  \bottomrule
  \end{tabular}
  }
  \caption{Force-point comparison with the Psota \etal~\cite{psotasensors2020} baseline using the same input keypoint tracks. Rows marked \emph{reimplemented classifier} use our reimplementation of the tag classifier; the other baseline rows use our tag reads. \emph{Wrong} is the fraction of matched detections assigned an incorrect identity.}
  \label{tab:psota}
\end{table}

Using the reimplemented classifier increases track-level IDF1\(_{\text{tag}}\) by \(2.6\) points on Pen~2 and \(18.4\) points on Pen~1, while HOTA remains unchanged at \(65.2\) and \(49.1\), respectively. \rosterID{} achieves at least \(40\) points higher IDF1\(_{\text{tag}}\) on both clips. The reconstructed tracks sometimes switch between pigs. In the track-level variant, one identity is assigned to each entire track, so these switches reduce naming precision.

\subsection{Parameter sensitivity}
\label{sec:supp_sensitivity}

We examine how the association-margin threshold \(\theta\), continuity-edge scale \(\kappa\), vote floor \(\nu\), and stability margin \(\gamma\) affect tracking and identification performance. Each parameter is varied separately on Pen~2 using the windowed solver, with the remaining settings fixed. The read--track association scale remains \(\sigma=0.45\) (\cref{eq:assoc-soft}).

\paragraph{Motion scale \(\alpha\).} We do not vary \(\alpha\) in this analysis. It affects the motion-cut threshold only when \(\alpha b\) exceeds \(4v_{95}\); otherwise, the speed-based term determines the threshold (\cref{eq:motioncut}). The body-size definitions and deployed \(\alpha\) values are given in \cref{sec:identity} of the main paper.

\paragraph{Association and continuity.} Removing association-margin cuts (\(\theta=0\)) while retaining motion-based cuts lowers force-point HOTA from \(96.37\) to \(91.74\) and increases the wrong-tag rate from 0.45\% to 2.45\% (\cref{tab:supp_sensitivity}). Removing continuity rewards (\(\kappa=0\)) increases the wrong-tag rate to 8.95\%.

At the abstain point, removing continuity rewards increases naming precision slightly, from 99.6\% to 99.8\%, but reduces Named coverage from 86.0\% to 66.5\%.

Force-point HOTA changes little near the deployed settings. It remains between \(96.32\) and \(96.48\) when \(\theta\) is varied from \(10\) to \(20\), \(\kappa\) from \(0.1\) to \(0.4\), or the vote floor from \(0.5\) to \(0.9\), with the other settings fixed. Increasing the vote floor from \(0.5\) to \(0.75\) reduces the wrong-tag rate from 0.45\% to 0.38\%. Named coverage changes more substantially: increasing \(\theta\) from \(10\) to \(20\) reduces coverage from 86.0\% to 76.6\%.

Window boundaries cannot cross uncertain-association intervals or continuity edges. At \(\theta=30\), the 689 uncertain-association intervals leave no valid boundaries for windowing. The full-clip solve also did not finish within the allocated time. At \(\theta=10\), there are 175 uncertain-association intervals, and we divide the clip into eleven windows.

\begin{table}[t]
\centering
\small
\setlength{\tabcolsep}{3pt}
\begin{tabular}{@{}llrrrr@{}}
\toprule
Param. & Value & Wrong (\%)\,\(\downarrow\) & HOTA\,\(\uparrow\) & Named\,\(\uparrow\) & Prec.\,\(\uparrow\) \\
\midrule
\(\theta\) & 0 & 2.45 & 91.74 & 94.4 & 99.8 \\
 & 5 & 2.12 & 92.39 & 92.0 & 99.8 \\
 & \underline{10.0} & \textbf{0.45} & 96.37 & 86.0 & 99.6 \\
 & 15 & 0.49 & 96.32 & 78.3 & 99.8 \\
 & 20 & \textbf{0.45} & \textbf{96.41} & 76.6 & 99.8 \\
 & 30 & \multicolumn{4}{c}{\emph{did not finish}} \\
\midrule
\(\kappa\) & 0 & 8.95 & 83.02 & 66.5 & 99.8 \\
 & 0.025 & 1.45 & 94.90 & 81.6 & 98.5 \\
 & 0.05 & 1.60 & 94.70 & 88.2 & 98.4 \\
 & \underline{0.1} & \textbf{0.45} & 96.37 & 86.0 & 99.6 \\
 & 0.2 & \textbf{0.45} & \textbf{96.41} & 84.4 & 99.8 \\
 & 0.4 & 0.53 & 96.34 & 92.9 & 99.6 \\
\midrule
vote floor & 0.0 & 1.56 & 94.68 & 88.8 & 98.5 \\
 & 0.25 & 1.64 & 94.64 & 88.4 & 98.4 \\
 & \underline{0.5} & 0.45 & 96.37 & 86.0 & 99.6 \\
 & 0.75 & \textbf{0.38} & \textbf{96.48} & 85.6 & 99.6 \\
 & 0.9 & 0.45 & 96.41 & 85.5 & 99.6 \\
\bottomrule
\end{tabular}
\caption{Parameter sensitivity on Pen~2, varying one parameter at a time. HOTA and Wrong use the force point; Named and Prec. use the abstain point. Wrong, Named, and Prec. are percentages. Underlining marks the deployed setting; bold marks the best value for each force-point metric within a parameter block.}
\label{tab:supp_sensitivity}
\end{table}

\paragraph{Stability margin.} Increasing \(\gamma\) from \(0.25\) to \(0.5\) reduces incorrect identity assignments from 55 to eight across the 2,700 annotated animal instances on Pen~2 (\cref{tab:supp_gamma}). For \(\gamma\) between \(0.5\) and \(12\), naming precision remains between 99.6\% and 99.9\%, while Named coverage generally decreases as the margin increases. We use \(\gamma=2.0\).

At the deployed margin, all nine incorrect identity assignments occur in three tracklets that each contain annotated detections from two animals. Increasing the margin does not consistently reduce Named coverage: coverage falls from 94.0\% at \(\gamma=0.5\) to 84.8\% at \(\gamma=1.0\), then rises to 89.1\% at \(\gamma=1.5\).

\begin{table}[t]
\centering
\small
\setlength{\tabcolsep}{3pt}
\begin{tabular}{@{}rrrrrr@{}}
\toprule
\(\gamma\) & Named det.\,\(\uparrow\) & Wrong\,\(\downarrow\) & Prec.\,\(\uparrow\) & Named\,\(\uparrow\) & Mean \(|A|\)\,\(\downarrow\) \\
\midrule
0.25 & 2603 & 55 & 97.9 & 96.4 & 2.34 \\
0.50 & 2537 & 8 & 99.7 & 94.0 & 2.15 \\
1.00 & 2289 & 3 & 99.9 & 84.8 & 2.28 \\
1.50 & 2406 & 8 & 99.7 & 89.1 & 2.34 \\
\underline{2.00} & 2323 & 9 & 99.6 & 86.0 & 2.51 \\
2.50 & 2322 & 9 & 99.6 & 86.0 & 2.53 \\
3.00 & 2322 & 9 & 99.6 & 86.0 & 2.54 \\
4.00 & 2310 & 9 & 99.6 & 85.6 & 2.54 \\
6.00 & 2122 & 4 & 99.8 & 78.6 & 2.70 \\
8.00 & 2113 & 4 & 99.8 & 78.3 & 2.71 \\
12.00 & 2079 & 3 & 99.9 & 77.0 & 2.74 \\
\bottomrule
\end{tabular}
\caption{Stability-margin sensitivity on 2,700 annotated animal instances from Pen~2. Each setting is solved independently using windowed stability testing. Named det. and Wrong are counts; Named and Prec. are percentages. Mean \(|A|\) is calculated over sets with at least two candidates. The deployed \(\gamma=2.0\) is underlined.}
\label{tab:supp_gamma}
\end{table}

\begin{table}[!ht]
  \centering
  \small
  \begin{tabular}{llrrr}
  \toprule
   & & \multicolumn{2}{c}{abstain} & force \\
  \cmidrule(lr){3-4}\cmidrule(lr){5-5}
  Tracker & Clip & \shortstack{\(\Delta\)Named\\(pp)} & \shortstack{\(\Delta\)Prec.\\(pp)} & \(\Delta\)HOTA \\
  \midrule
  Keypoint & Pen~2 & \(+7.9\) & \(+0.1\) & \(+0.1\) \\
   & Pen~1 & \(+10.1\) & \(-0.1\) & \(-0.2\) \\
  \midrule
  SAM3 & Pen~2 & \(+0.7\) & \(\phantom{+}0.0\) & \(-0.3\) \\
   & Pen~1 & \(+5.2\) & \(-5.2\) & \(-1.9\) \\
  \midrule
  BoT-SORT & Pen~2 & \(\phantom{+}0.0\) & \(\phantom{+}0.0\) & \(\phantom{+}0.0\) \\
   & Pen~1 & \(+2.1\) & \(-0.2\) & \(+0.5\) \\
  \midrule
  ByteTrack & Pen~2 & \(+1.4\) & \(+0.9\) & \(\phantom{+}0.0\) \\
   & Pen~1 & \(-1.6\) & \(+3.5\) & \(+1.2\) \\
  \bottomrule
  \end{tabular}
  \caption{Changes in performance when lowering \(\gamma\) from \(2.0\) to \(0.5\), calculated as the metric at \(0.5\) minus its value at \(2.0\). Named and precision changes are percentage points; HOTA changes are score points. Each setting is solved independently.}
  \label{tab:supp_gamma_transfer}
\end{table}

\begin{table*}[!t]
\centering
\normalsize
\begin{tabular}{llrrrrrrr}
\toprule
Clip & Target (min) & Windows & Stability (min) & Named & Prec. & Ambig. & Full U\(\to\)R & Full R\(\to\)U \\
\midrule
Pen~2 & 2.5 & 22 & 0.26 & 82.6 & 99.6 & 15.5 & 240 & 56 \\
Pen~2 & 5 & 11 & 0.43 & 86.0 & 99.6 & 12.0 & 292 & 18 \\
Pen~2 & 10 & 6 & 0.74 & 80.6 & 99.5 & 17.5 & 168 & 38 \\
Pen~2 & 20 & 3 & 1.34 & 74.9 & 99.8 & 23.2 & 0 & 24 \\
Pen~2 & Full & 1 & 3.42 & 75.9 & 99.8 & 22.1 & -- & -- \\
\midrule
Pen~1 & 2.5 & 22 & 6.31 & 58.4 & 99.6 & 37.3 & -- & -- \\
Pen~1 & 5 & 12 & 9.68 & 59.3 & 99.7 & 36.4 & -- & -- \\
Pen~1 & 10 & 6 & 34.10 & 59.0 & 97.4 & 36.6 & -- & -- \\
Pen~1 & 20 & 3 & -- & \multicolumn{5}{c}{\emph{not completed}} \\
Pen~1 & Full & 1 & -- & \multicolumn{5}{c}{\emph{not completed}} \\
\bottomrule
\end{tabular}
\caption{Effect of stability-test window size. Named, Prec., and Ambig. are percentages. The Pen~2 transition columns count instances changing from an unreported identity (U) in the full-clip output to a reported identity (R) under windowing, or vice versa. Neither the 20-minute nor full-clip Pen~1 test completed within the allocated time.}
\label{tab:supp_window_size}
\end{table*}

\paragraph{Stability margin across trackers and clips.}
On Pen~2 keypoint tracks, \(\gamma=0.5\) gives higher Named coverage and naming precision, fewer incorrect identity assignments, and smaller mean candidate sets than \(\gamma=2.0\) (\cref{tab:supp_gamma}). We compare the two margins across all four trackers and both clips to examine whether these improvements extend to the other evaluations (\cref{tab:supp_gamma_transfer}).

With the keypoint tracker, lowering \(\gamma\) from \(2.0\) to \(0.5\) increases Named coverage by 7.9 percentage points on Pen~2 and 10.1 percentage points on Pen~1, while precision changes by \(+0.1\) and \(-0.1\) percentage points, respectively. For SAM3 on Pen~1, coverage increases by 5.2 percentage points, but precision decreases by 5.2 percentage points and force-point HOTA decreases by \(1.9\) points.

On Pen~2, the feeder-time intervals contain the ground-truth values for all nine animals at \(\gamma=2.0\), compared with seven at \(\gamma=0.5\). At the lower margin, the intervals exclude the ground-truth values for animals 1292 and 1297. Force-point mean absolute error is unchanged at \(0.22\) minutes.

\subsection{Effect of windowed stability testing}
\label{sec:supp_windowing}

We vary the target window length used for stability testing while keeping all identity-assignment thresholds fixed. The initial and force-point optimizations assign identities jointly across the entire clip. Each stability test instead optimizes one window, keeping the identities of tracklets that cross its boundaries fixed. This reduces computation, but prevents the test from considering changes to those identities. \Cref{tab:supp_window_size} compares runtime, Named coverage, naming precision, and the percentage of animal instances with two or more candidate IDs. HOTA is omitted because it treats abstention as fragmentation.

On Pen~2, five-minute windows reduce stability-test time from \(205.0\) to \(25.6\) seconds compared with full-clip testing. Named coverage increases from 75.9\% to 86.0\%, while naming precision decreases from 99.8\% to 99.6\%.

Larger windows do not consistently reduce ambiguity because moving the boundaries changes the alternatives considered during stability testing and subsequent roster exclusion. On Pen~2, 20-minute windows give lower Named coverage than the full-clip test (74.9\% versus 75.9\%). On Pen~1, increasing the target from five to ten minutes raises solve time from \(9.68\) to \(34.10\) minutes without reducing ambiguity and lowers precision from 99.7\% to 97.4\%. Neither the 20-minute nor the full-clip test finished within the allocated time.

\subsection{Differences in Named coverage}
\label{sec:supp_named_diagnosis}

Compared with Pen~2, all four trackers produce more tracklets on Pen~1 and have lower HOTA before identity assignment. More of their detections also belong to tracklets that receive no identity evidence from tag reads (\cref{tab:abstain_diagnosis}). For the keypoint tracker, this percentage increases from 28.9\% to 50.6\%, while Named coverage decreases from 86.0\% to 59.3\%. The clips differ in pen geometry, animal group, camera unit, season, and occlusion, so the comparison cannot isolate their individual effects on coverage.

\begin{table}[!htbp]
  \centering
  \resizebox{\columnwidth}{!}{%
  \begin{tabular}{@{}lrrr@{}}
    \toprule
    Tracker & Tracklets & No tag evidence (\%) & Named \\
    \midrule
    SAM3 & 248 \(\rightarrow\) 456 & 13.5 \(\rightarrow\) 39.0 & 91.9 \(\rightarrow\) 76.0 \\
    BoT-SORT & 819 \(\rightarrow\) 1356 & 21.7 \(\rightarrow\) 45.1 & 86.8 \(\rightarrow\) 68.0 \\
    ByteTrack & 830 \(\rightarrow\) 1388 & 17.7 \(\rightarrow\) 43.7 & 86.1 \(\rightarrow\) 68.3 \\
    Keypoint & 607 \(\rightarrow\) 1334 & 28.9 \(\rightarrow\) 50.6 & 86.0 \(\rightarrow\) 59.3 \\
    \bottomrule
  \end{tabular}%
  }
  \caption{Tracklet counts, tag evidence, and Named coverage on Pen~2 and Pen~1. Each cell shows Pen~2 \(\rightarrow\) Pen~1. The middle column gives the percentage of detections belonging to tracklets whose tag reads provide no identity evidence after applying the vote floor. Roster exclusion can still assign these tracklets an identity. The last two columns are percentages.}
  \label{tab:abstain_diagnosis}
\end{table}

SAM3 produces fewer, longer tracklets. An identity assigned to a longer tracklet applies to more detections, which may explain its higher Named coverage. Its tracklets without tag evidence tend to be short. On Pen~1, SAM3 has higher Named coverage, while the keypoint tracker has higher naming precision and force-point HOTA.

Named also includes observations with a singleton candidate set but no reported identity. SAM3 has 107 such observations on Pen~2 and 148 on Pen~1, compared with 6 and 3, respectively, for the keypoint tracker.

\begingroup
\setlength{\textfloatsep}{12pt plus 2pt minus 2pt}
\setlength{\intextsep}{7pt plus 2pt minus 2pt}

\subsection{Soft read-track association on bounding box trackers}
\label{sec:supp_assoc}
For keypoint tracks, soft association uses the distance between a tag and the tagged ear, scaled by the inter-ear distance. Bounding boxes provide neither ear location. We therefore compare soft association based on box centers with unique-box containment for all three box trackers on both clips.

\paragraph{Setup.} We use the soft association rule in \cref{eq:assoc-soft} of the main paper, replacing the ear location with the box center and the inter-ear distance with \(\sqrt{wh}\), where \(w\) and \(h\) are the box width and height. We keep \(\sigma=0.45\).

\begin{table}[!t]
  \centering
  \setlength{\tabcolsep}{4pt}
  \renewcommand{\arraystretch}{0.86}
  \resizebox{\columnwidth}{!}{
    \begin{tabular}{lcccc}
  \toprule
  Assoc.\ & IDF1\(_{\text{tag}}\)\,\(\uparrow\) & IDAcc\,\(\uparrow\) & Named\,\(\uparrow\) & Prec.\,\(\uparrow\) \\
  \midrule
  \multicolumn{5}{@{}l}{\textbf{Pen 2, January}} \\
  \midrule
  \multicolumn{5}{@{}l}{\emph{SAM3}} \\
  Containment & 93.1 & 87.8 & \textbf{91.9} & \textbf{99.8} \\
  Soft & \textbf{93.4} & \textbf{88.3} & \textbf{91.9} & \textbf{99.8} \\
  \midrule
  \multicolumn{5}{@{}l}{\emph{YOLOv11 + BoT-SORT}} \\
  Containment & \textbf{85.3} & \textbf{78.7} & 86.8 & \textbf{95.9} \\
  Soft & 83.2 & 76.2 & \textbf{87.2} & 94.4 \\
  \midrule
  \multicolumn{5}{@{}l}{\emph{YOLOv11 + ByteTrack}} \\
  Containment & \textbf{86.1} & \textbf{79.3} & \textbf{86.1} & 96.8 \\
  Soft & 85.5 & 78.0 & 83.2 & \textbf{97.4} \\
  \midrule
  \multicolumn{5}{@{}l}{\textbf{Pen 1, September}} \\
  \midrule
  \multicolumn{5}{@{}l}{\emph{SAM3}} \\
  Containment & \textbf{77.6} & \textbf{67.9} & 76.0 & \textbf{96.2} \\
  Soft & 75.4 & 67.5 & \textbf{79.3} & 89.4 \\
  \midrule
  \multicolumn{5}{@{}l}{\emph{YOLOv11 + BoT-SORT}} \\
  Containment & \textbf{75.0} & \textbf{60.7} & 68.0 & \textbf{99.7} \\
  Soft & 71.9 & 60.2 & \textbf{72.0} & 90.5 \\
  \midrule
  \multicolumn{5}{@{}l}{\emph{YOLOv11 + ByteTrack}} \\
  Containment & \textbf{72.8} & \textbf{60.4} & 68.3 & \textbf{92.8} \\
  Soft & 67.1 & 55.4 & \textbf{68.8} & 85.8 \\
  \bottomrule
  \end{tabular}
  }
  \caption{Containment versus soft read--track association for the three bounding-box trackers at the \textbf{abstain point} on both one-hour clips. Named and Prec. are percentages. \textbf{Bold} marks the better rule within each tracker and clip.}
  \label{tab:identity_assoc}
\end{table}
\begin{table}[!t]
  \centering
  \setlength{\tabcolsep}{4pt}
  \renewcommand{\arraystretch}{0.86}
  \resizebox{\columnwidth}{!}{
    \begin{tabular}{lccccc}
  \toprule
  Assoc.\ & HOTA\,\(\uparrow\) & IDF1\(_{\text{tag}}\)\,\(\uparrow\) & IDAcc\,\(\uparrow\) & Cov\,\(\uparrow\) & Prec\,\(\uparrow\) \\
  \midrule
  \multicolumn{6}{@{}l}{\textbf{Pen 2, January}} \\
  \midrule
  \multicolumn{6}{@{}l}{\emph{SAM3}} \\
  Containment & \textbf{91.7} & \textbf{96.2} & \textbf{94.9} & \textbf{96.2} & \textbf{98.7} \\
  Soft & \textbf{91.7} & \textbf{96.2} & \textbf{94.9} & 96.1 & \textbf{98.7} \\
  \midrule
  \multicolumn{6}{@{}l}{\emph{YOLOv11 + BoT-SORT}} \\
  Containment & \textbf{79.3} & \textbf{87.1} & \textbf{84.9} & \textbf{89.4} & \textbf{94.9} \\
  Soft & 78.1 & 84.7 & 81.9 & 87.8 & 93.2 \\
  \midrule
  \multicolumn{6}{@{}l}{\emph{YOLOv11 + ByteTrack}} \\
  Containment & \textbf{78.2} & \textbf{86.5} & \textbf{84.6} & \textbf{90.2} & \textbf{93.8} \\
  Soft & 77.2 & 85.9 & 83.5 & 89.4 & 93.4 \\
  \midrule
  \multicolumn{6}{@{}l}{\textbf{Pen 1, September}} \\
  \midrule
  \multicolumn{6}{@{}l}{\emph{SAM3}} \\
  Containment & \textbf{65.8} & \textbf{73.7} & \textbf{71.2} & 83.7 & \textbf{85.0} \\
  Soft & 63.0 & 70.9 & 68.9 & \textbf{85.4} & 80.6 \\
  \midrule
  \multicolumn{6}{@{}l}{\emph{YOLOv11 + BoT-SORT}} \\
  Containment & 57.0 & \textbf{67.0} & \textbf{64.6} & \textbf{81.3} & \textbf{79.4} \\
  Soft & \textbf{59.3} & 65.6 & 63.1 & \textbf{81.3} & 77.6 \\
  \midrule
  \multicolumn{6}{@{}l}{\emph{YOLOv11 + ByteTrack}} \\
  Containment & \textbf{58.6} & \textbf{67.9} & \textbf{66.1} & \textbf{84.9} & \textbf{77.8} \\
  Soft & 52.7 & 62.6 & 60.5 & 82.3 & 73.5 \\
  \bottomrule
  \end{tabular}
  }
  \caption{Force-point counterpart to \cref{tab:identity_assoc}. Cov and Prec are percentages. Containment is the deployed rule; \textbf{bold} marks the better rule within each tracker and clip.}
  \label{tab:identity_assoc_force}
\end{table}

\paragraph{Results.} Containment gives higher IDAcc and IDF1\(_{\text{tag}}\) in most comparisons at both operating points (\cref{tab:identity_assoc,tab:identity_assoc_force}). An exception is BoT-SORT on Pen~1, where soft association increases force-point HOTA by \(2.3\) points but reduces IDAcc by 1.5 percentage points.

Soft association can increase Named coverage while reducing naming precision. For SAM3 on Pen~1, coverage increases from 76.0\% to 79.3\%, while precision decreases from 96.2\% to 89.4\%.

Soft association can attribute one tag read to several tracks. Unique-box containment limits attribution to one track, but that track may still belong to the wrong animal.

In two frames on Pen~1, a correctly read tag lay outside the SAM3 box for the pig with that tag and inside only a neighboring pig's box.

\subsection{Processing time}
\label{sec:supp_throughput}

\Cref{tab:supp_throughput} reports processing time by stage on the Pen~1 clip, including video decoding and writing the outputs.

\begin{table}[!htbp]
\centering
\small
\resizebox{\columnwidth}{!}{
\begin{tabular}{@{}lrrr@{}}
\toprule
Stage & Wall time & Per frame & fps \\
\midrule
\modelname{} (GPU) & 37\,min 40\,s & 41.9\,ms & 23.9 \\
Keypoint model, incl.\ decode (GPU) & 22\,min 55\,s & 25.5\,ms & 39.2 \\
Tracker association (CPU)           & 5\,min 27\,s  & 6.1\,ms  & 164.8 \\
\rosterID{}, windowed (CPU)      & 9\,min 40\,s & ---      & --- \\
\midrule
\textbf{Total, run sequentially}    & \textbf{75\,min 42\,s} & & \\
\bottomrule
\end{tabular}
}
\caption{\textbf{Processing time for one hour of video.} The Pen~1 clip contains \(53{,}907\) frames at \(1280\times720\) resolution and \(15\)\,fps (\(59.9\) minutes). Timings use one H200 GPU and 16 CPU cores.}
\label{tab:supp_throughput}
\end{table}

Sequential processing takes \(1.26\) times the video duration. Clips from different pens can be processed independently because \rosterID{} assigns identities separately using each pen's roster.

\clearpage
\endgroup

\end{document}